\documentclass[pdflatex,iicol,sn-mathphys-num]{sn-jnl}

\usepackage[T1]{fontenc}
\usepackage[utf8]{inputenc}
\usepackage[ngerman,english]{babel}

\usepackage{graphicx}
\usepackage{wrapfig}
\usepackage{tikz}
\usetikzlibrary{arrows.meta,positioning,decorations.pathreplacing,calc,fit}
\newcommand{\figscale}{1.0}
\usepackage{multirow}
\usepackage{amsmath,amssymb}
\usepackage{booktabs}
\usepackage{xcolor}
\usepackage{siunitx}
\usepackage{microtype}
\usepackage[normalem]{ulem}

\DeclareMathOperator*{\argmax}{arg\,max}
\newcommand{\field}[1]{\texttt{#1}}

\newcommand{\val}[1]{\textsc{\MakeLowercase{#1}}}

\newcommand{\Fnn}{\field{surname}}
\newcommand{\Fvn}{\field{given-name}}
\newcommand{\Fgd}{\field{birth-date}}
\newcommand{\fnn}{\field{surname}}
\newcommand{\fvn}{\field{given-name}}
\newcommand{\fgd}{\field{birth-date}}

\begin{document}

\title[]{%
  Ensembles of Vision--Language Models for Information Extraction from Historical Archival Records}

\author*[1,2]{\fnm{Arthur} \sur{Matei}}\email{arthur.matei@tu-dortmund.de}
\author[1,2]{\fnm{Gernot A.} \sur{Fink}}\email{gernot.fink@tu-dortmund.de}

\affil*[1]{\orgdiv{Department of Computer Science}, \orgname{TU Dortmund University},
  \orgaddress{\city{Dortmund}, \country{Germany}}}
\affil[2]{\orgname{Lamarr Institute for Machine Learning and Artificial Intelligence},
  \orgaddress{\city{Dortmund}, \country{Germany}}}

\abstract{%
Archives hold large series of digitized but undescribed forms, and generative vision--language models can
now extract fields from them by prompt alone. Such a model does not indicate which of its
extractions to trust, and annotations to train or check it are scarce. We therefore combine five
heterogeneous vision--language models into an ensemble whose agreement both chooses the
extracted value and estimates its reliability. We evaluate the ensemble with zero-shot and with
fine-tuned ensemble members and add a trainable selector that chooses among the ensemble members' candidates.
On the cover cards (CM/1 Cover) and application questionnaires (CM/1 Application) of the
archival CM/1 collection, we compare the zero-shot setting with one in which a few hundred
documents are annotated, an amount an archive can realistically provide. Without annotations, the majority vote is more accurate than the best ensemble member on the
cover cards, and the number of agreeing ensemble members orders the extractions by reliability on both
document types. With these annotations, the selector improves both the value and
its reliability estimate, above all on the harder questionnaires, and gains further from candidates
obtained by beam search. Fine-tuning all five ensemble members on the same documents and keeping the
majority vote is nevertheless the most beneficial use of such a budget on both document types,
and it keeps agreement as an estimate of reliability.
}


\maketitle

\section{Introduction}
\label{sec:introduction}

Although digitization makes archival records viewable, it does not make them findable. Archives hold large series
of forms, registers and index cards that have been scanned but never \emph{described}, that is,
recorded item by item with the few data that let a user find them, because describing them by
hand is labor-intensive work~\cite{Wolf2025-CMA,Matei2026-RAI}. Generative, instruction-following
vision--language models (VLMs)~\cite{Zhou2026-LVLM} answer in free text, whereas earlier VLMs mainly aligned images with texts for retrieval and classification.
They can already extract a handful of fields from a scanned form by prompt
alone, without training material that matches the target collection in handwriting, language or
layout.

Extracting a field's value from a record is often more than reading it. On a simple card the
value is written in one place and only has to be transcribed. On a dense questionnaire the
surname may appear in a header and the given name in a family table. Additionally, archives may
describe certain fields with a closed set of categories that differ from what is written on the
document. A model that assists an archive in describing its records thus has to analyze the
layout to locate and combine the parts of a value, read them and interpret them in the archive's
terms. We therefore speak of \emph{information extraction}, which combines all of these steps,
instead of recognition and speak of reading only where a value is transcribed.

\begin{figure*}[t]
\centering
\renewcommand{\figscale}{0.92}%
\providecommand{\figscale}{1.0}
\providecommand{\field}[1]{\texttt{#1}}

{
\def\figsmall{\fontsize{7}{8.4}\selectfont}%
\def\figtiny{\fontsize{6}{7}\selectfont}%
\def\figbase{\fontsize{8}{9.6}\selectfont}%
\definecolor{mA}{RGB}{31,86,148}
\definecolor{mB}{RGB}{196,110,32}
\definecolor{mC}{RGB}{62,130,80}
\definecolor{mD}{RGB}{140,74,150}
\definecolor{mE}{RGB}{150,60,60}
\definecolor{okgreen}{RGB}{47,120,60}
\definecolor{nogrey}{RGB}{110,110,110}

\begin{tikzpicture}[
    scale=\figscale, transform shape,
    font=\figbase,
    box/.style    = {draw, rounded corners=1.5pt, align=center, inner sep=2.2pt,
                     minimum height=4.2mm},
    model/.style  = {box, text=white, font=\figsmall\bfseries, minimum width=18.5mm,
                     draw=none},
    read/.style   = {box, fill=white, font=\figsmall\ttfamily, minimum height=3.6mm,
                     minimum width=16.5mm},
    cand/.style   = {box, fill=black!3, font=\figsmall\ttfamily, minimum height=4mm,
                     minimum width=21mm},
    rule/.style   = {box, fill=black!5, minimum width=23mm, font=\figsmall},
    lbl/.style    = {font=\figsmall\itshape, text=black!55, align=center, anchor=south,
                     execute at begin node={\hyphenpenalty=10000\exhyphenpenalty=10000}},
    ar/.style     = {-{Straight Barb[length=1.2mm]}, line width=.5pt},
  ]

  \node[inner sep=0pt, draw=black!30, line width=.4pt]
       (card) at (-0.25,-0.08) {\includegraphics[width=21mm]{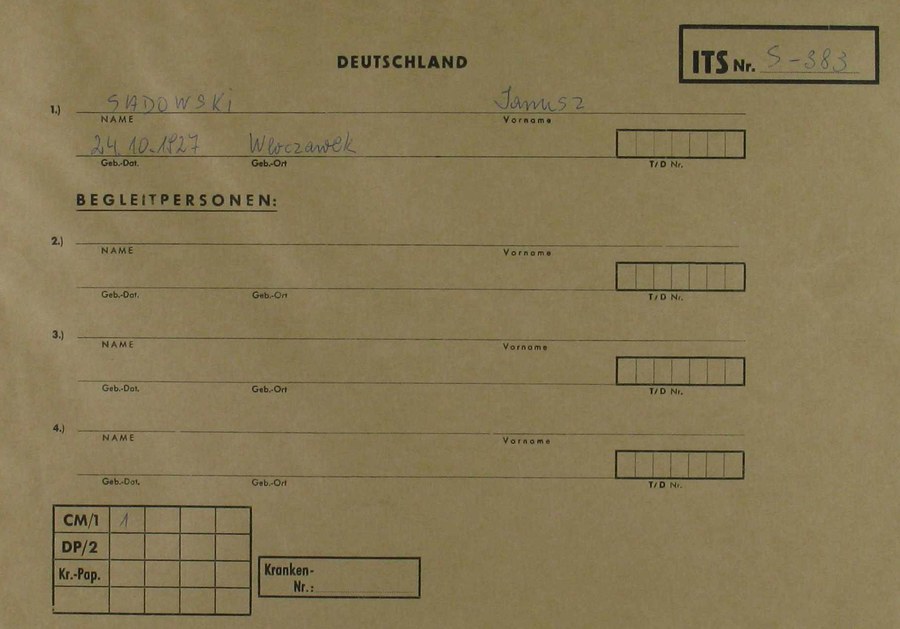}};
  \node[inner sep=0pt, draw=black!45, line width=.5pt, above=3.2mm of card]
       (slot) {\includegraphics[width=32mm]{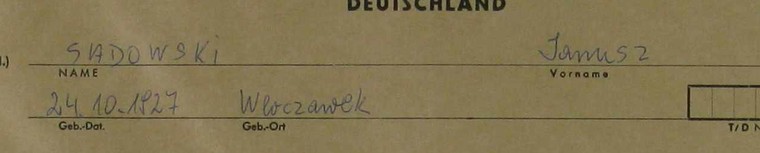}};
  \coordinate (bxa) at ($(card.north west)!0.13!(card.south west)$);
  \coordinate (bxb) at ($(card.north east)!0.30!(card.south east)$);
  \node[draw=black!60, line width=.5pt, fill=none, inner sep=0pt, fit=(bxa)(bxb)] (box) {};
  \draw[black!45, line width=.35pt] (box.north west) -- (slot.south west);
  \draw[black!45, line width=.35pt] (box.north east) -- (slot.south east);
  \node[font=\figtiny\itshape, text=black!55, align=center, inner sep=0pt, above=1mm of slot]
       {enlarged for readability only
       };
  \node[font=\figsmall\itshape, text=black!55, inner sep=0pt, below=1mm of card]
       {input image};

  \foreach \n/\c/\t/\y in {m1/mA/Qwen3.5/1.52, m2/mB/Gemma-3/0.88, m3/mD/Ministral-3/0.24,
                           m4/mC/InternVL3.5/-0.40, m5/mE/GLM+Qwen3.5/-1.04}
      \node[model, fill=\c] (\n) at (3.0,\y) {\t};

  \draw[draw=black!40, line width=.5pt] (card.east) -- (1.62,-0.08);
  \draw[draw=black!40, line width=.5pt] (1.62, 1.52) -- (1.62,-1.04);
  \foreach \m/\y in {m1/1.52, m2/0.88, m3/0.24, m4/-0.40, m5/-1.04}
      \draw[ar, draw=black!40] (1.62,\y) -- (\m.west);

  \foreach \n/\c/\t/\y in {r1/mA/SADOWSKI/1.52, r2/mB/SADOWSKI/0.88, r3/mD/SADOWSKI/0.24,
                           r4/mC/SADOWSKY/-0.40, r5/mE/SADOWSKL/-1.04}
      \node[read, draw=\c] (\n) at (5.25,\y) {\t};
  \foreach \m/\r/\c in {m1/r1/mA, m2/r2/mB, m3/r3/mD, m4/r4/mC, m5/r5/mE}
      \draw[ar, draw=\c] (\m.east) -- (\r.west);

  \node[cand] (c1) at (7.65, 0.88) {SADOWSKI \quad $3\times$};
  \node[cand] (c2) at (7.65,-0.40) {SADOWSKY \quad $1\times$};
  \node[cand] (c3) at (7.65,-1.04) {SADOWSKL \quad $1\times$};

  \draw[ar, draw=mA, rounded corners=1.5pt]
       (r1.east) -- (6.42, 1.52) -- (6.42, 1.0) -- ([yshift=1.2mm]c1.west);
  \draw[ar, draw=mB] (r2.east) -- (c1.west);
  \draw[ar, draw=mD, rounded corners=1.5pt]
       (r3.east) -- (6.42, 0.24) -- (6.42, 0.76) -- ([yshift=-1.2mm]c1.west);
  \draw[ar, draw=mC] (r4.east) -- (c2.west);
  \draw[ar, draw=mE] (r5.east) -- (c3.west);

  \node[rule] (p1) at (11.4, 0.55) {majority vote\\[-1pt]{\figtiny\itshape no annotations}};
  \node[rule, fill=black!12, draw=black!70, line width=.6pt]
       (p2) at (11.4,-0.65) {\textbf{learned selector}\\[-1pt]{\figtiny\itshape few annotations}};

  \draw[decorate, decoration={brace, amplitude=1.4mm}, black!45]
       ([xshift=1.5mm]c1.north east) -- ([xshift=1.5mm]c3.south east)
       coordinate[midway, xshift=1.6mm] (tip);
  \coordinate (spine) at (9.75, 0);
  \draw[draw=black!50, line width=.5pt] (tip) -- (tip -| spine);
  \draw[draw=black!50, line width=.5pt] (9.75, 0.55) -- (9.75,-0.65);
  \draw[ar, draw=black!50] (9.75, 0.55) -- (p1.west);
  \draw[ar, draw=black!50] (9.75,-0.65) -- (p2.west);

  \node[box, fill=white, draw=black!65, dashed, minimum width=46mm]
       (conf) at (11.55,-2.4)
       {\figsmall\textbf{how far to trust each value}\\[1pt]
        \figsmall\textcolor{okgreen}{\textbf{5 of 5 agree: \SI{98.06}{\percent}}}
        \quad\textcolor{nogrey}{no two agree: \SI{28.57}{\percent}}};
  \draw[ar, dashed, draw=black!65, rounded corners=1.5pt]
       (p1.east) -- ++(0.32,0) coordinate (ag) -- (ag |- conf.north)
       node[pos=0.5, right, font=\figtiny\itshape, text=black!55, inner sep=1.5pt]
       {agreement count};
  \draw[ar, dashed, draw=black!65] (p2.south) -- (p2.south |- conf.north)
       node[midway, left, font=\figtiny\itshape, text=black!55, inner sep=1.5pt]
       {selector score};

  \node[lbl] at (3.0, 1.80)   {five zero-shot\\models};
  \node[lbl] at (5.25, 1.80)   {one extraction\\each};
  \node[lbl] at (7.65, 1.80)  {identical extractions\\merge into candidates};
  \node[lbl] at (11.4, 1.80) {output\\value};
\end{tikzpicture}
}
\caption{Overview of the method on a cover card of the CM/1 validation split; the detail
enlarges its one filled person slot, and the extractions shown are illustrative variants of its
surname. With beam search, each model outputs several ranked extractions instead of one
(Section~\ref{sec:storage}). The dashed box gives the accuracy on the CM/1 Cover test split where all
five models agree and where no two agree (Table~\ref{tab:agreement}).}\label{fig:overview}
\end{figure*}

Knowing how far to trust a result is the harder problem. A VLM's answer looks equally
plausible whether it is right or wrong, and an archive that receives a million extracted values cannot
check them all but has to decide which to publish without review. Annotations are scarce as well, so a method that needs a large training set
is not applicable, and one that cannot say which outputs need checking leaves the costly
part to the archive.

We therefore combine five \emph{heterogeneous} VLMs of 4 to 8 billion parameters into an ensemble (Figure~\ref{fig:overview}).
Their agreement serves both purposes, since the value most models extract becomes the output and
the number of models that agree on it estimates its reliability. Used zero-shot, the ensemble
needs no annotations. With a few hundred annotated documents, an archive can additionally fit a
selector that chooses among the members' extractions, or fine-tune the members. We evaluate
these settings on the fully annotated CM/1 collection~\cite{Wolf2025-CMA,Matei2026-RAI}. Its two
document types are cover cards (CM/1 Cover) and application questionnaires (CM/1 Application),
or Covers and Applications for short, with about \num{10000} test documents of each type. They
differ sharply in difficulty, as the best zero-shot model reaches a field accuracy of
\SI{69.76}{\percent} on Covers but only \SI{38.56}{\percent} on Applications.

Our three contributions follow how many annotated documents an archive can provide.
\begin{itemize}
  \item We evaluate an ensemble of five heterogeneous zero-shot VLMs that needs no annotations,
        using the agreement of its members both to choose the extracted value and to estimate
        its reliability (Section~\ref{sec:label-free}). We compare the ensemble's majority vote
        with zero-shot and fine-tuned models and with confidence-weighted votes, measure how the
        accuracy of an extraction depends on the number of models that agree on it, and examine
        how additional candidates per model affect the vote and the oracle.
  \item We propose a gradient-boosted selector that chooses among the ensemble's candidates by
        scoring each in relation to its rivals (Section~\ref{sec:selection}). We evaluate how its accuracy depends on the number of
        annotated documents and how much it gains from candidates obtained by beam search and from
        alternative tokens.
  \item We compare the selector with fine-tuning on the same annotated documents
        (Section~\ref{sec:finetune}), both for a single model and for an ensemble whose five
        members are each fine-tuned and combined by the majority vote.
\end{itemize}

Section~\ref{sec:related} reviews related work, Section~\ref{sec:method} describes the method
and Section~\ref{sec:experiments} reports the experiments. Section~\ref{sec:discussion}
discusses them and their limitations, Section~\ref{sec:workflow} derives a workflow for archives,
and Section~\ref{sec:conclusion} wraps up with a conclusion.

\section{Related work}
\label{sec:related}

\subsection{Key information extraction}
Key information extraction was long approached as a pipeline over recognized text, made
substantially stronger by layout-aware pre-trained encoders such as
LayoutLM~\cite{Xu2020-LayoutLM} and their many successors~\cite{Ding2024-VRDSurvey}. These
models inherit the errors of an upstream OCR engine. Donut~\cite{Kim2022-Donut} and
Pix2Struct~\cite{Lee2023-Pix2Struct} map the image directly to a structured string, which
removes the OCR engine but bakes the extraction schema into a fine-tuned decoder. On historical
material, where recognition itself is error-prone, models that recognize text and label entities
jointly~\cite{Carbonell2018-Joint,Rouhou2022-Transformer} have turned whole series of registers
into searchable databases~\cite{Tarride2023-Paris}. All of these are supervised: they presuppose
labeled material in the hand, language and layout of the target collection, which is what an
undescribed collection lacks. As a reference we fine-tune a model on subsets  of the train
split at different sizes and measure its accuracy gap to our zero-shot and fine-tuned ensembles (Sections~\ref{sec:single} and~\ref{sec:ft-members}).

\subsection{Prompted vision--language models on archival material}
Instruction-following VLMs move the schema from the training set into the prompt. Multimodal
LLMs outperform conventional OCR on nineteenth-century German city directories and can
post-correct their own transcriptions~\cite{Greif2025-mLLM}, and on German index cards Vafaie et
al.~\cite{Vafaie2025-BZKOpen} find that prompt design and inference settings carry much of the
performance. The CM/1 dataset~\cite{Wolf2025-CMA} was built to measure
few-shot extraction with large VLMs on archival forms, and fine-tuning on it has been shown to
teach a model the normalization conventions of its target~\cite{Matei2026-RAI}. A zero-shot
ensemble cannot learn those conventions, so they are stated in the prompt and enforced by a
postprocessor here (Section~\ref{sec:normalisation}), and the gap to supervised models is
largest where the target is a convention.

\subsection{Agreement and confidence as reliability signals}
Without annotations, consistency is the usual surrogate for confidence.
Self-consistency~\cite{Wang2023-SelfConsistency} samples one model repeatedly and keeps the
recurring answer; test-time augmentation varies the input instead, and Archibald and
Martinez~\cite{Archibald2026-TTA} use the agreement between augmented readings of historical
records as a confidence score. You et al.~\cite{You2022-Predicting} use the number of agreeing
classifiers to estimate the accuracy of a model on unlabeled data, and show that labeling the
low-agreement samples first improves retraining more than labeling random ones. We extend
agreement across heterogeneous VLMs on a structured extraction task, and measure what each
agreement level is worth on annotated data rather than assuming it, since models can also agree
through shared bias~\cite{Ding2026-Agreement}.

Besides agreement, a model's token probabilities can signal reliability, but they are poorly
calibrated in modern networks~\cite{Guo2017-Calibration} and, for generated text, mix uncertainty about the
content with uncertainty about its wording~\cite{Kuhn2023-Semantic}. We find them too weak as
voting weights but useful for comparing candidates
(Sections~\ref{sec:weighted} and~\ref{sec:pool-selector}).

\subsection{Ensembles and stacking}
An ensemble combines its members either by a fixed rule such as voting or
averaging~\cite{Dietterich2000-Ensemble} or by a combiner learned from data, known as stacked
generalization~\cite{Wolpert1992-Stacked}. Here the base models emit strings
rather than class scores, so there is no shared output space to average over. The combiner must
choose among extractions, and the correct value may be in none of them. We therefore report the
oracle as the theoretical optimum of any selecting combiner, treat candidate generation and selection
separately, and learn the selection from few annotated documents.

\section{Method}
\label{sec:method}

Figure~\ref{fig:overview} gives an overview of the procedure. Five vision--language models
extract the field values of a document independently; either zero-shot, i.e.\ controlled by a prompt
alone and without having seen any annotations (Sections~\ref{sec:models}
and~\ref{sec:preprocessing}), or fine-tuned on few data. Each ensemble member outputs one JSON object by greedy decoding, or several
ranked ones by beam search, and we store the probability of every generated token
(Section~\ref{sec:storage}). The extractions are normalized and compared field by field, which
gives a set of candidate values and the members that produced each (Section~\ref{sec:normalisation}).
Without annotations, a majority vote over the candidates decides the output value, and the
number of members that agree on it serves as an estimate of its reliability
(Section~\ref{sec:matching}). With a few annotated documents, a trainable selector takes over
both roles (Section~\ref{sec:selector-method}).

We apply the method to two document types of the CM/1 collection~\cite{Wolf2025-CMA,Matei2026-RAI},
which are described in Section~\ref{sec:data}. CM/1 Cover consists of cover cards that share a simple layout. CM/1 Application consists of the first
pages of dense questionnaires with a variety of layouts. We refer to them as Covers and
Applications for short. Where a setting depends on the document type, we state it for each.

Throughout, a \emph{field} is a category of information, such as
\fnn{}, \fgd{} or \field{religion}, never one occurrence of it. An \emph{extraction}, or
\emph{extracted field value}, is what one ensemble member, or a rule that combines the members, outputs for
one field of one person on one document. Depending on field and document type, an
extraction is a transcription of visible text or the result of locating, combining and
interpreting information from several places on the page (Section~\ref{sec:gt-convention}). The
\emph{annotated field value}, or \emph{annotation}, is the corresponding label.

\subsection{Ensemble members}
\label{sec:models}
Agreement can separate correct from incorrect extractions only if an incorrect extraction is
unlikely to be repeated by other members. Two checkpoints of one model family would probably
share many of their errors, so that the number of agreeing members would say little about
correctness. We therefore combine five models that differ in how they process the page, not
only in their weights. Each is used at a fixed input resolution per document type, which is
higher on Applications because their pages are larger and denser.

\begin{description}
  \item[Qwen3.5-4B]~\cite{Qwen2026-Qwen35} processes the image at its native
    aspect ratio, with a visual token budget limited by \field{max\_pixels}, which we set to
    $1280\cdot28^2$ on Covers and $3072\cdot28^2$ on Applications.
  \item[Gemma-3-4b-it]~\cite{Gemma2025-Three} encodes the image with a
    SigLIP~\cite{Zhai2023-SigLIP} vision tower at a fixed $896\times896$ pixels into 256 image
    tokens.
  \item[InternVL3.5-4B]~\cite{Wang2025-InternVL35} combines an InternViT encoder with a
    Qwen3-4B language model. The image is cut into tiles of $448\times448$ pixels, at most
    \num{4} on Covers and \num{24} on Applications.
  \item[Ministral-3-8B]~\cite{Liu2026-Ministral3} combines a Mistral language model with a
    Pixtral-style encoder that keeps the image's aspect ratio and scales its longest edge to
    \num{1120} pixels on Covers and \num{1540} on Applications.
  \item[GLM-OCR~\cite{Duan2026-GLMOCR} + Qwen3.5-4B] is a two-stage composite model. GLM-OCR, a
    CogViT encoder with a \num{0.5}B decoder, transcribes the document at its default
    resolution, and the text-only Qwen3.5-4B extracts the fields from this transcription. In
    preliminary experiments, GLM-OCR's own extraction mode confused fields systematically, and
    additional instructions in the prompt made this worse, probably because of its small
    decoder.
\end{description}

The members thus differ in their vision encoder, in their effective resolution and in how
closely vision and language are coupled, and the composite model extracts the fields without seeing
the image. The variety is nonetheless smaller than the list suggests, since three of the five
share a Qwen language model: Qwen3.5 itself, the second stage of the composite model and the decoder
of InternVL3.5. Their vision encoders differ, so an error in recognizing a character need not
be shared, but errors that originate in the language model can be.

\subsection{Prompts}
\label{sec:preprocessing}
All members receive the same prompt per document type; in the composite model, the second stage
receives it together with the transcription. We developed the prompts on a small subset of the
validation split. Each asks for a single line of JSON with fixed keys and nothing else. Beyond
that, four properties of the prompt mattered most.

\begin{description}
  \item[Printed labels] The prompt names the printed labels of the form under which each field
    is written, instead of describing the layout in prose, which scored lower. It states which
    person's fields are wanted where several are listed, and which parts of the page to
    ignore, such as empty sections, stamps and margin notes. Without this, the members filled
    empty sections with invented persons.
  \item[Verbatim values] Values are copied exactly as written. Asked for normalized values
    such as ISO dates, the members reordered day, month and year and scrambled digits, so all
    conversion is left to the normalization (Section~\ref{sec:normalisation}).
  \item[Archival terms] Where the annotation uses the archive's vocabulary rather than the
    words on the form (Section~\ref{sec:gt-convention}), the prompt lists the archive's terms,
    taken from the train split, and asks to map the entry onto one of them.
  \item[No example values] The prompt gives no example values, since
    they leak into the output. E.g., a prompt containing an example date produced that same date on
    unrelated documents.
\end{description}

\subsection{Decoding and token confidence}
\label{sec:storage}
All members decode greedily, which yields one extraction per field and member and forms the
\field{greedy} candidate pool. For the \field{beam} pool, each member decodes again with beam
search of width \num{5} and returns its five highest-scoring sequences, i.e.\ up to five ranked
extractions per field; for the composite model, only the second stage uses beam search.

For every generated token we store the log-probability of the chosen token, the five most
probable alternatives with their log-probabilities, and the character span the token produced
in the decoded output. The log-probabilities are computed from the raw logits, before any
logits processor, and for a beam sequence along that sequence's own path through the beam. The
character spans make the probabilities comparable \emph{across} members. The five tokenizers
differ, so token positions are not comparable, but all members share the characters of their
output, and through the spans the confidence of any substring, such as an extraction, can be
computed for every member.

Let a model generate the sequence $y_1, \dots, y_L$ for the input $x$, i.e.\ the image and the
prompt, and let $z_{t,k}$ be its raw logit for vocabulary entry $k \in \mathcal{V}$ at decoding
step $t$. The confidence of token $y_t$ is the probability the model assigned to it,
\begin{equation}
p_t \;=\; P(y_t \mid y_{<t}, x) \;=\; \frac{\exp z_{t,y_t}}{\sum_{k \in \mathcal{V}} \exp z_{t,k}}.
\label{eq:tokenconf}
\end{equation}
A model writes all fields of a document into one sequence, so the confidence of an extraction
is computed over its own tokens alone. Let $S(v)$ be the decoding steps whose character spans
overlap the extraction $v$, including a token shared with the surrounding JSON syntax. The
confidence of $v$ is the geometric mean of their probabilities,
\begin{equation}
\begin{split}
c(v) &\;=\; \exp\Bigl(\frac{1}{|S(v)|}\sum_{t \in S(v)} \log p_t\Bigr) \\
     &\;=\; \Bigl(\prod_{t \in S(v)} p_t\Bigr)^{1/|S(v)|} \;\in\; (0, 1],
\end{split}
\label{eq:confidence}
\end{equation}
which does not depend on how many tokens a tokenizer needs for the value. Every confidence in
this paper is this quantity. An extraction whose span cannot be located, in particular an empty
one, receives the neutral confidence $c = 0.5$.

\subsection{Comparing extractions}
\label{sec:normalisation}
\label{sec:alignment}
Every extraction is normalized before it is compared with the annotation or with another
member's extraction, so that differences in formatting do not count as disagreement. The rules are deliberately narrow: case and accent folding,
whitespace and punctuation, and dates, which are parsed from the many written forms that occur
(day--month--year with Roman-numeral months, month names in six languages, ordinals, two-digit
years mapped to the 20th century) and written as ISO dates. Names are
compared as an unordered multiset of tokens, so \val{KOWALSKI, JAN} matches
\val{JAN KOWALSKI}.

For one field of one annotated person, let $V_m$ be the set of distinct normalized extractions
of member $m$, one in the \field{greedy} pool and up to five in the \field{beam} pool. The
candidates are $V = \bigcup_m V_m$, and $M(v) = \{m : v \in V_m\}$ are the members that produced
candidate $v$. A member thus counts once per candidate, however many of its beam sequences
contain it, and $c_m(v)$ denotes the confidence (Equation~\ref{eq:confidence}) of its
highest-ranked extraction of $v$. An empty extraction counts as a candidate of its own, so
members can agree that a field is blank.

\subsection{Majority vote}
\label{sec:matching}
\label{sec:perfield}
\label{sec:tiebreak}
The majority vote outputs the candidate produced by the most members,
\begin{equation}
\hat{v} \;=\; \argmax_{v \,\in\, V} \; |M(v)|,
\label{eq:majority}
\end{equation}
and its \emph{agreement count} $|M(\hat{v})|$, between one and five, serves as the estimate of
its reliability. Each extraction receives its own count, so reliability is estimated per
extracted value rather than per document (Section~\ref{sec:metrics}).

Whenever two or more candidates share the highest count, the vote is undefined. This happens in
two forms, when no two members agree or when two values draw, and on a considerable share of the
annotated field values (Section~\ref{sec:tiebreak-ablation}). In these cases we compare the
extractions by similarity instead of equality. Let $v_m$ be the highest-ranked extraction of
member $m$ and $c_m = c(v_m)$ its confidence. The output value is the tied candidate closest to
all members' extractions,
\begin{equation}
\hat{v} \;=\; \argmax_{v \,\in\, V^{*}} \;\sum_{m} c_m \bigl(1 - \mathrm{CER}(v, v_m)\bigr),
\label{eq:tiebreak}
\end{equation}
where $V^{*}$ is the set of tied candidates and the sum runs over every member that takes part,
including those whose extractions are not tied. Since $\sum_m c_m$ is the same for every
candidate, Equation~\ref{eq:tiebreak} equivalently minimizes the confidence-weighted character
error rate to all extractions, so $\hat{v}$ is a weighted \emph{medoid} of the extractions,
restricted to the tied values. Unlike a centroid, a medoid is always a value some member
actually extracted. Remaining ties are broken lexically, so the result does not depend on the
order in which the members are listed.

The rule relies on the observation that tied extractions are often near-misses of one another,
so the value closest to all of them recovers a partial agreement that exact matching discards.
Section~\ref{sec:tiebreak-ablation} compares it with other rules, including rules that
prefer the most accurate members.

\subsection{Trainable selector}
\label{sec:selector-method}
Given annotated documents, the choice among the candidates can be learned instead. For each candidate,
a selector estimates the probability that it is correct, and the candidate with the highest
probability is the output. The estimate draws on the members that produced the candidate and on
the competing candidates of the same field, so each candidate is scored in relation to the rest
of the pool. This makes selection a binary
classification of tabular feature vectors rather than a structured prediction, so a
gradient-boosted decision tree ensemble~\cite{Ke2017-LightGBM} suffices (LightGBM,
\num{63} leaves, \num{400} trees, learning rate \num{0.05}), which is trainable on a CPU. The score
of the selected candidate replaces the agreement count as the reliability estimate, on a
continuous scale instead of five levels, i.e., the ensemble size.

The selector is fitted on the extractions of annotated documents of the train split. Each
candidate is a training example, positive if it equals the annotation after normalization and
negative otherwise. If no member produced the annotated value, all candidates of that field are
negative. We keep these cases in the training data, because the selector meets them on the test
split as well, where its score should then be low. The zero-shot members have not seen the train split, so their extractions of it are as
error-prone as those of the test split. Each candidate $v$ is described by four groups of
features:
\begin{itemize}
  \item \textbf{support}: the number of members that produced $v$, $|M(v)|$, and its share of
    the members that take part, one indicator per member for whether it produced $v$ and, in the
    \field{beam} pool, the best and mean rank of $v$ among their sequences,
    the number of members whose highest-ranked sequence is $v$, and whether $v$ is supported by
    several members of which at least one ranked it lower;
  \item \textbf{confidence}: the mean, minimum, maximum and sum of the confidences $c_m(v)$
    over $M(v)$, and the mean and minimum over $M(v)$ of the producing member's margin between
    its most and second most probable token, averaged over the tokens of $v$;
  \item \textbf{relational}: the number of competing candidates, the highest confidence among
    them and its difference to the highest confidence of $v$, and the mean and minimum
    character error rate between $v$ and its competitors;
  \item \textbf{value}: the length of $v$, its number of digits, whether it is empty, and an
    indicator of the field.
\end{itemize}
In a pool combining several decodings (Section~\ref{sec:pool}), indicators for which
decoding produced $v$ are added. Like every selection rule, the selector is bounded by the oracle (Section~\ref{sec:metrics}).

\section{Experiments}
\label{sec:experiments}

The experiments are ordered by how many documents an archive can justify annotating and
answer three questions. How accurate is the zero-shot ensemble, and how well does agreement
estimate the reliability of its extractions (Section~\ref{sec:label-free})? How much does a
selector fitted on few annotated documents add (Section~\ref{sec:selection})? And are
\num{500} annotated documents better spent on the selector or on fine-tuning the members
(Section~\ref{sec:finetune})? Sections~\ref{sec:data} and~\ref{sec:metrics} first introduce the
data and the metrics.

\subsection{Dataset}
\label{sec:data}
\begin{figure*}[t]
\centering
\definecolor{fSur}{RGB}{0,114,178}
\definecolor{fGiv}{RGB}{86,170,220}
\definecolor{fDat}{RGB}{230,159,0}
\definecolor{fPla}{RGB}{204,121,167}
\definecolor{fNat}{RGB}{0,158,115}
\definecolor{fRel}{RGB}{213,94,0}
\def\cf{0.008}%
\def\coverW{5.2cm}\def\applW{4.3cm}
\newsavebox{\cmCoverBox}\newsavebox{\cmApplBox}%
\pgfmathsetlengthmacro\cmw{1984*\cf*1cm}\pgfmathsetlengthmacro\cmh{1384*\cf*1cm}%
\sbox{\cmCoverBox}{\includegraphics[width=\cmw,height=\cmh]{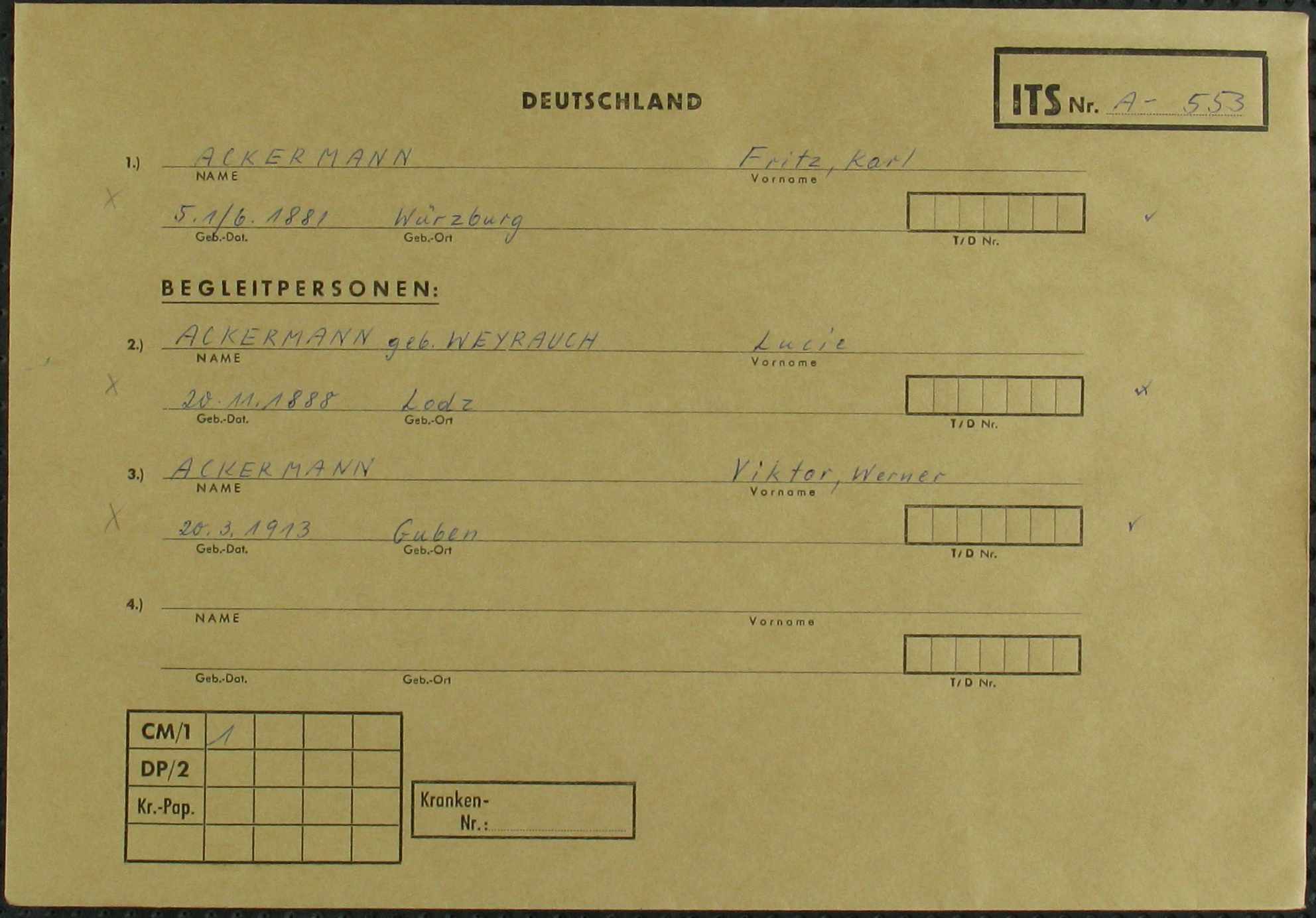}}%
\pgfmathsetlengthmacro\cmw{1232*\cf*1cm}\pgfmathsetlengthmacro\cmh{1728*\cf*1cm}%
\sbox{\cmApplBox}{\includegraphics[width=\cmw,height=\cmh]{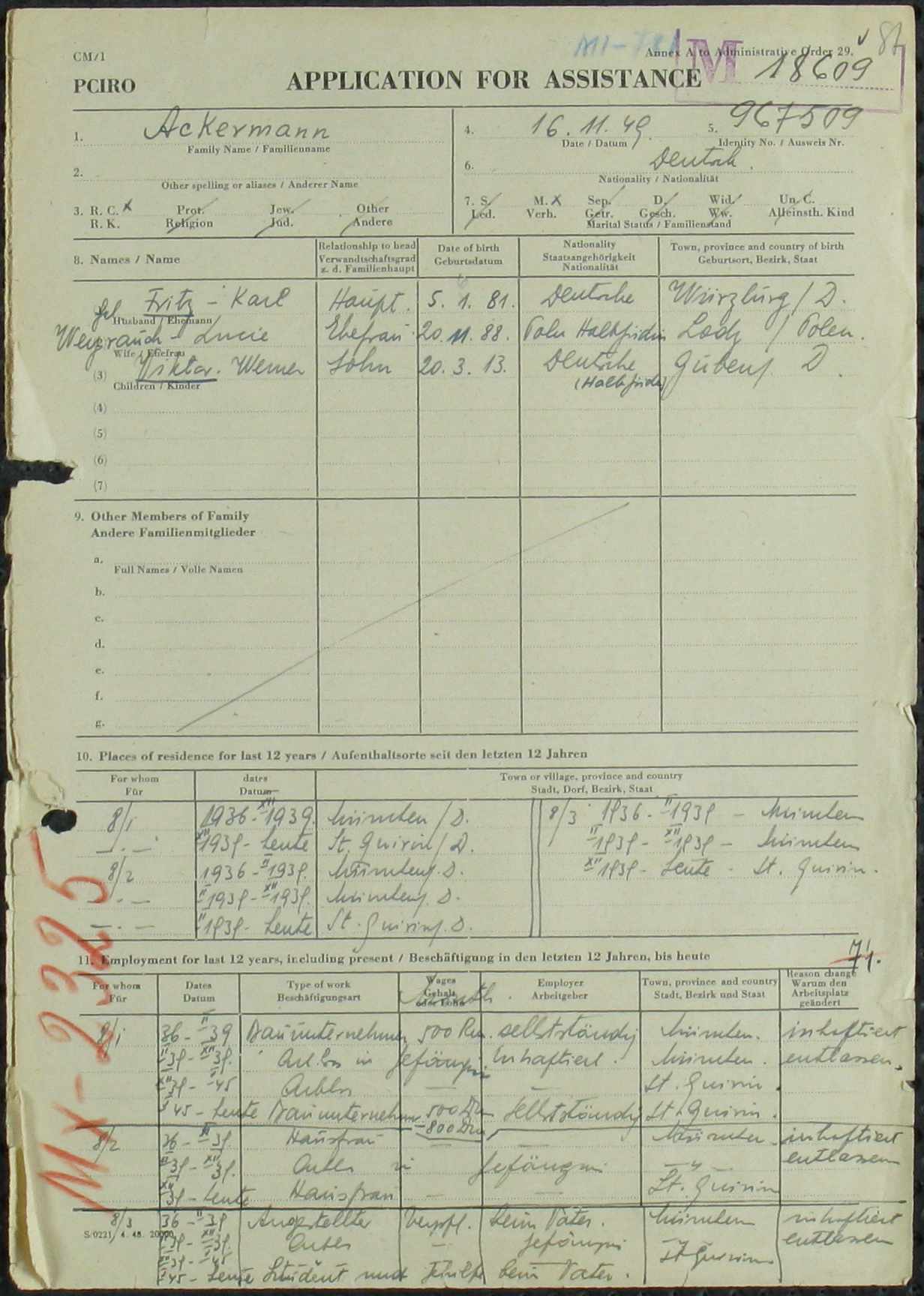}}%
\newcommand{\cmcrop}[9]{%
  \pgfmathsetmacro\cw{(#5-#3)*\cf}\pgfmathsetmacro\ch{(#6-#4)*\cf}%
  \begin{scope}
    \clip (#7,#8) rectangle ++(\cw,-\ch);
    \node[anchor=north west, inner sep=0] at ({#7-#3*\cf},{#8+#4*\cf}) {\usebox{#2}};
  \end{scope}
  \draw[#9, line width=0.8pt] (#7,#8) rectangle ++(\cw,-\ch);
  \coordinate (#1-nw) at (#7,#8);
  \coordinate (#1-ne) at ({#7+\cw},#8);
  \coordinate (#1-w) at (#7,{#8-\ch/2});
  \coordinate (#1-e) at ({#7+\cw},{#8-\ch/2});
}
\newcommand{\cmcropr}[9]{%
  \pgfmathsetmacro\cl{#7-(#5-#3)*\cf}%
  \cmcrop{#1}{#2}{#3}{#4}{#5}{#6}{\cl}{#8}{#9}}
\begin{tikzpicture}[
    lab/.style={font=\fontsize{7}{8}\selectfont\ttfamily, inner sep=1pt},
    lead/.style={line width=0.5pt}]
  \node[anchor=north west, inner sep=0] at (0,-1.55)
    {\resizebox{\coverW}{!}{\usebox{\cmCoverBox}}};
  \node[anchor=north west, inner sep=0] at (11.68,0)
    {\resizebox{\applW}{!}{\usebox{\cmApplBox}}};
  \begin{scope}[shift={(0,-1.55)}, x=\coverW/1984, y=-\coverW/1984, line width=0.6pt]
    \draw[fSur] (250,205) rectangle (660,280);  \coordinate (cs) at (660,205);
    \draw[fGiv] (1090,205) rectangle (1400,280); \coordinate (cg) at (1400,242);
    \draw[fDat] (240,295) rectangle (520,370);  \coordinate (cd) at (520,370);
  \end{scope}
  \begin{scope}[shift={(11.68,0)}, x=\applW/1232, y=-\applW/1232, line width=0.6pt]
    \draw[fSur] (170,145) rectangle (470,210);  \coordinate (as) at (170,210);
    \draw[fRel] (90,262) rectangle (450,312);   \coordinate (ar) at (90,287);
    \draw[fGiv] (150,370) rectangle (420,425);  \coordinate (ag) at (150,398);
    \draw[fDat] (560,370) rectangle (692,425);  \coordinate (ad) at (626,425);
    \draw[fNat] (692,370) rectangle (882,430);  \coordinate (an) at (787,430);
    \draw[fPla] (882,370) rectangle (1150,425); \coordinate (ap) at (1016,425);
  \end{scope}
  \cmcropr{Ar}{\cmApplBox}{90}{262}{450}{312}{11.53}{-0.30}{fRel}
  \cmcrop {Cs}{\cmCoverBox}{250}{205}{660}{280}{5.35}{-1.60}{fSur}
  \cmcropr{As}{\cmApplBox}{170}{145}{470}{210}{11.53}{-1.60}{fSur}
  \cmcrop {Cg}{\cmCoverBox}{1090}{205}{1400}{280}{5.35}{-2.57}{fGiv}
  \cmcropr{Ag}{\cmApplBox}{150}{370}{420}{425}{11.53}{-2.57}{fGiv}
  \cmcrop {Cd}{\cmCoverBox}{240}{295}{520}{370}{5.35}{-3.55}{fDat}
  \cmcropr{Ad}{\cmApplBox}{560}{370}{692}{425}{11.53}{-3.55}{fDat}
  \cmcropr{An}{\cmApplBox}{692}{370}{882}{430}{11.53}{-4.45}{fNat}
  \cmcropr{Ap}{\cmApplBox}{882}{370}{1150}{425}{11.53}{-5.35}{fPla}
  \node[lab, anchor=south west] at (Cs-nw) {surname};
  \node[lab, anchor=south west] at (Cg-nw) {given-name};
  \node[lab, anchor=south west] at (Cd-nw) {birth-date};
  \node[lab, anchor=south east] at (Ar-ne) {religion};
  \node[lab, anchor=south east] at (As-ne) {name};
  \node[lab, anchor=south east] at (Ad-ne) {birth-date};
  \node[lab, anchor=south east] at (An-ne) {nationality};
  \node[lab, anchor=south east] at (Ap-ne) {birth-place};
  \draw[lead, black!60] (As-w) -- ++(-0.15,0) |- (Ag-w);
  \draw[lead, fSur] (cs) -- (Cs-w);
  \draw[lead, fGiv] (cg) -- (Cg-w);
  \draw[lead, fDat] (cd) -- (Cd-w);
  \draw[lead, fRel] (ar) -- (Ar-e);
  \draw[lead, fSur] (as) -- (As-e);
  \draw[lead, fGiv] (ag) -- (Ag-e);
  \draw[lead, fDat] (ad) -- (Ad-e);
  \draw[lead, fNat] (an) -- (An-e);
  \draw[lead, fPla] (ap) -- (Ap-e);
\end{tikzpicture}
\caption{A cover card from CM/1 Cover (left) and the first application page from CM/1
Application (right) of the same CM/1 case~\cite{Wolf2025-CMA,Matei2026-RAI}. The crops in the middle show the extracted fields of
each, framed in corresponding colors.}\label{fig:data-example}
\end{figure*}

All experiments use CM/1~\cite{Wolf2025-CMA}, the Care and Maintenance case files that the
International Refugee Organization (IRO) created between 1947 and 1951 for displaced persons
applying for its assistance, preserved and scanned by the Arolsen Archives. The collection
comprises \num{140114} cases. Among other documents, a case holds a cover card and an
application questionnaire, the latter printed on several form variants and in several languages, among them English, German,
French and Polish. The archive has indexed the cases manually, and the index is
publicly available. From this, Wolf et al.~\cite{Wolf2025-CMA} built benchmarks for the names and
birth dates of the persons on Covers and of the head of family on Applications, and
Matei et al.~\cite{Matei2026-RAI} added the place of birth, nationality and religion of
Applications, as well as data for family members (CM/1~v2).
We use the cover cards (CM/1 Cover) and the first application pages (CM/1 Application) with the splits published there.
Table~\ref{tab:data} gives the sizes of the collection sizes and Figure~\ref{fig:data-example} shows an example of both document types; for further details on the
collection we refer to the two dataset publications~\cite{Wolf2025-CMA,Matei2026-RAI}.

\begin{table}[t]
\caption{Sizes of the two CM/1 document types. An\-no\-tat\-ed field values are the unit over which
all ac\-cu\-ra\-cies are computed.}\label{tab:data}
\begin{tabular*}{\columnwidth}{@{\extracolsep{\fill}}lrr@{}}
\toprule
 & CM/1 Cover & CM/1 Appl. \\
\midrule
Documents, train & \num{120602} & \num{90427} \\
\quad validation & \num{4988}   & \num{5000}  \\
\quad test       & \num{9980}   & \num{10000} \\
\midrule
Fields extracted & 3/person & 5 \\
Persons/document & 1--4 & 1 \\
Annot. field values, train & \num{540072} & \num{452135} \\
\quad validation   & \num{22638} & \num{25000} \\
\quad test         & \num{44946} & \num{50000} \\
\botrule
\end{tabular*}
\end{table}

A cover card lists the applicant and up to three accompanying persons in four printed, numbered
slots, most of which are blank. All cards share one printed layout, and the entries are
handwritten~\cite{Wolf2025-CMA}. For every person listed we extract the \fnn{}, the \fvn{} and
the \fgd{}, so a card yields between three and twelve annotated field values. The cover cards
are \emph{finding aids} like the index cards in~\cite{Matei2026-LAV}. Such documents exist in
almost every archive and are the basis for searching its holdings. Extracting their fields is
therefore a typical archival task and a step toward making the holdings digitally available.
The first application page, in contrast, is a dense questionnaire that lists the applicant's
whole family. We extract five fields of the head
of family: \field{name}, \field{birth-date}, \field{birth-place}, \field{nationality} and
\field{religion}. Religion is recorded once per family, mostly by a ticked box among printed
denominations, otherwise by hand next to them~\cite{Matei2026-RAI}. The value of a field is not
always written in one place. A model first has to find the head of family among the persons
listed, and the surname may appear in a header while the given name appears in the family
table~\cite{Wolf2025-CMA}.

\label{sec:gt-convention}
The annotations are not transcriptions but the archive's index: names in uppercase, dates in ISO
format and all values in German, whatever the language of the form. On Covers the
difference is mostly orthographic, and a correct reading matches the annotation after
normalization (Section~\ref{sec:normalisation}). On Applications the index interprets the
form. Names are re-spelled, so ``\val{SENYSHYN} Wolodimir'' is annotated
\val{WOLODYMYR SENYSZYN}. Only the town of birth is annotated, although the form asks for town,
province and country~\cite{Matei2026-RAI}. Nationality and religion are translated into a small
closed vocabulary of German terms, e.g., an English form reading ``German-Jew'' is annotated
\val{DEUTSCHER, JUDE} and ``Ev.-Lut.'' becomes \val{EVANGELISCH-LUTHERISCH}. On
these pages a value has to be located, combined and interpreted as well as read, so a faithful
transcription of the page would not match many annotations, above all on \field{nationality}
and \field{religion}, where the target is a categorical term the archive has assigend rather than
the text on the form. A fine-tuned model can learn these terms from the
annotations (Section~\ref{sec:single}), whereas a zero-shot model knows them only if the prompt
supplies them (Section~\ref{sec:preprocessing}). We do not merge near-synonyms such as
\val{KATHOLISCH} and \val{RÖMISCH-KATHOLISCH}, because deciding that they denote the same value
is a claim about the sources, not normalization.

Annotations at this scale are an exception in archival practice. Archives usually index only a
few key fields, and annotating thousands of documents for a further field is labor-intensive
work~\cite{Wolf2025-CMA,Matei2026-RAI}. Because CM/1 is annotated in full, it allows us to
simulate an archive's situation on the same documents under different assumptions. To assume
that an archive has few annotations, we fit the selector and fine-tune Qwen3.5-4B on small
subsets of the train split, drawn at document level. In our experience an archive can provide
about \num{500} annotated documents~\cite{Matei2026-LAV}, so we use this number as the budget. To find out what the same methods achieve when annotations
are not the limit, we also fit them on the full train split. The fully annotated test split, in
turn, measures every method on all \num{9980} covers and \num{10000} applications, including the
zero-shot ensemble, which an archive would run without any annotations.

\subsection{Metrics}
\label{sec:metrics}
We evaluate per field rather than per document. Document-level accuracy is too coarse, as a
single wrong character in one field marks the whole document as wrong, although its other fields
may well be correct. For example, Qwen3.5 fine-tuned on the whole train split extracts
\SI{85.85}{\percent} of the annotated field values on Covers correctly, but all fields of a
document for only \SI{55.65}{\percent} of the documents.

Our main measure, \emph{field accuracy}, is the share of annotated field values whose extraction
equals the annotation after normalization (Section~\ref{sec:normalisation}). It is computed over
all annotated field values of the test split, and an empty annotation counts as correct only if
the extraction is empty as well. On Covers, the persons a member extracts are paired with the
annotated persons by the similarity of their names. An annotated person without a pair counts as
wrong in all three fields instead of shrinking the denominator, and the extractions of all members
paired with the same annotated person form the candidates of its fields. Apart from this
grouping, the test annotations are used only for scoring. Grouping the persons across the members
instead, without annotations, and keeping those that at least two members extracted lowers the
accuracy of the vote by \num{0.09} points. Differences in accuracy are given in percentage points. The
\emph{character error rate} (CER) shows how far a value is off. Over $N$ annotated field values
$y_i$ with extractions $\hat{y}_i$ it is
\begin{equation}
\mathrm{CER} = \frac{1}{N} \sum_{i=1}^{N} \frac{d(\hat{y}_i, y_i)}{|y_i|},
\label{eq:cer}
\end{equation}
where $d$ is the Levenshtein distance and $|y_i|$ the number of characters of the annotation.
Lower is better, and a missing extraction, $\hat{y}_i$ empty, contributes \num{1}; for an empty
annotation the term is \num{0} if the extraction is empty and \num{1} otherwise. The
\emph{oracle} counts an annotated field value as correct if at least one member offers the
annotated value among its candidates, and thus bounds every rule that selects among them. For
review, an archive would accept the most reliable extractions and send the rest to a reviewer.
We therefore order the extractions by a reliability estimate, the agreement count or the
selector's score, and accept them from the most reliable downwards. For each cut-off we report
two numbers: the \emph{accepted share}, i.e.\ the share of all annotated field values that is
accepted, and the accuracy of the accepted extractions (Figure~\ref{fig:cumulative}).

\begin{table*}[t]
\caption{Single-model field accuracy in percent on the CM/1 Cover and CM/1 Application test splits.
Best zero-shot per field in bold. CM/1 Application columns are \field{name},
\field{birth-date}, \field{birth-place}, \field{nationality} and \field{religion}. The last seven
rows are Qwen3.5-4B fine-tuned on $n$
documents, each set contained in the next larger one, and on the whole train split (\num{120}K CM/1 Cover / \num{90}K CM/1 Application documents).
\textsuperscript{\textdagger}\,Budget taken as realistic for an archive (Section~\ref{sec:data}).
}\label{tab:single}
\setlength{\tabcolsep}{2pt}%
\begin{tabular*}{\textwidth}{@{\extracolsep{\fill}}lcccccccccc@{}}
\toprule
& \multicolumn{4}{c}{CM/1 Cover} & \multicolumn{6}{c}{CM/1 Application} \\
\cmidrule(lr){2-5}\cmidrule(lr){6-11}
Model & \Fnn{} & \Fvn{} & \Fgd{} & All & \field{name} & \field{b-date} & \field{b-place} & \field{nat.} & \field{relig.} & All \\
\midrule
Qwen3.5-4B   & 73.88 & \textbf{68.01} & \textbf{67.41} & \textbf{69.76} & \textbf{34.81} & \textbf{44.99} & 28.71 & 28.97 & \textbf{55.30} & \textbf{38.56} \\
GLM+Qwen     & \textbf{75.05} & 59.92 & 63.38 & 66.11 & 22.22 & 26.78 & 16.34 & 17.80 & 26.16 & 21.86 \\
Ministral-3  & 66.45 & 64.66 & 59.51 & 63.54 & 33.32 & 36.87 & \textbf{29.20} & \textbf{43.09} & 48.26 & 38.15 \\
InternVL3.5  & 58.93 & 45.52 & 54.12 & 52.86 & 17.30 & 25.77 & 10.27 & 9.72 & 27.99 & 18.21 \\
Gemma-3-4b   & 55.61 & 53.26 & 43.35 & 50.74 & 10.50 & 10.08 & 8.02 & 13.91 & 35.15 & 15.53 \\
\midrule
\multicolumn{11}{@{}l}{supervised reference: Qwen3.5-4B, fine-tuned on \emph{n} training documents} \\
\quad $n=100$      & 77.10 & 65.12 & 71.67 & 71.30 & 36.44 & 42.51 & 26.00 & 61.43 & 63.18 & 45.91 \\
\quad $n=500$\textsuperscript{\textdagger} & 80.50 & 69.62 & 79.74 & 76.62 & 40.49 & 47.96 & 27.49 & 69.98 & 75.78 & 52.34 \\
\quad $n=1\,000$   & 82.14 & 71.71 & 83.03 & 78.96 & 41.75 & 50.52 & 30.77 & 73.42 & 77.11 & 54.71 \\
\quad $n=5\,000$   & 86.58 & 78.25 & 88.17 & 84.33 & 45.21 & 57.93 & 32.54 & 77.73 & 82.89 & 59.26 \\
\quad $n=10\,000$  & 86.53 & 78.07 & 87.18 & 83.93 & 48.27 & 60.22 & 34.37 & 80.06 & 83.40 & 61.26 \\
\quad $n=25\,000$  & 87.66 & 80.59 & 89.53 & 85.93 & 51.17 & 62.74 & 37.13 & 82.09 & 85.03 & 63.63 \\
\quad all          & 87.32 & 80.18 & 90.05 & 85.85 & 49.03 & 60.41 & 35.92 & 79.30 & 83.80 & 61.69 \\
\botrule
\end{tabular*}
\end{table*}

\subsection{Zero-shot ensemble}
\label{sec:label-free}

Without annotations, the extractions have to be combined by a rule computed from the ensemble members'
extractions and their token probabilities alone. After a single-model baseline (Section~\ref{sec:single}), we analyze to what extent the agreement count orders the greedy extractions by reliability (Section~\ref{sec:agreement}), compare tie-breaks
(Section~\ref{sec:tiebreak-ablation}), and test confidence weighting and larger pools (Section~\ref{sec:weighted}).

\subsubsection{Single-model baseline}
\label{sec:single}
A combination of the five extractions is only worth its cost if it is more accurate than the members it combines,
so the individual zero-shot models are the baseline for everything that follows; the best of
them on each field is the comparison row of the agreement table (Section~\ref{sec:agreement}).
Table~\ref{tab:single} gives their per-field accuracy for both document types. Its last seven
rows are Qwen3.5-4B fine-tuned on as few as \num{100} documents up to the whole train split, the
supervised reference of this paper.

The table shows two patterns. All models are considerably less accurate on Applications than on
Covers, and fine-tuning achieves most of its gain with a small share of the annotations.

Applications are much harder to analyze than Covers, as a cover is a sparse card, while an application is a
dense questionnaire whose annotation translates rather than transcribes
(Section~\ref{sec:data}). The best zero-shot model, Qwen3.5, reaches \SI{69.76}{\percent} on
Covers but only \SI{38.56}{\percent} on Applications, and the weaker models fall further
behind.

For the supervised rows we fine-tune Qwen3.5-4B, the strongest zero-shot model overall on both
document types, with QLoRA~\cite{Dettmers2023-QLoRA} of rank \num{8} on the attention
projections, an effective batch size of \num{16} and a learning rate of \num{1e-4} on Covers
and \num{2e-4} on Applications, for at most eight epochs (\num{20} for \num{100}
documents) with early stopping on the CER of the validation split. As in Section~\ref{sec:data}, the budget is
\num{500} annotated documents, and Sections~\ref{sec:agreement} and~\ref{sec:selector-budget} compare fine-tuning with the vote and the selector
at that budget. To study how accuracy depends on the number of annotations, we additionally
fine-tune on \num{100}, \num{1000}, \num{5000}, \num{10000} and \num{25000} documents and on
the whole train split, where each training set is contained in the next larger one. Fine-tuning makes
Qwen3.5 more accurate than every zero-shot model, but its gain saturates early. Trained on the
whole train split, it gains \num{16.09} points on Covers and \num{23.13} on Applications. With
\num{5000} documents, about \SI{4}{\percent} and \SI{6}{\percent} of the train splits, it
already achieves \SI{90.55}{\percent} and \SI{89.49}{\percent} of this gain. At the
realistic budget of \num{500} documents, it reaches \SI{76.62}{\percent} and
\SI{52.34}{\percent}.

\begin{table*}[t]
\caption{Agreement level against accuracy and CER on the CM/1 Cover and CM/1 Application test
splits. Accuracies and shares in percent, CER as a fraction; \emph{Share} is the percentage of all
annotated field values at that agreement level. \emph{best indiv.}\ is the zero-shot model
most accurate on each field in Table~\ref{tab:single}, under \emph{All fields} the model most
accurate overall; \emph{fine-tuned} is Qwen3.5-4B fine-tuned on \num{500} annotated documents
(Table~\ref{tab:single}); \emph{vote} is the majority vote. The \emph{oracle} (Section~\ref{sec:metrics}) outputs no value and
therefore has no CER.}\label{tab:agreement}
\setlength{\tabcolsep}{1pt}%
\begin{tabular*}{\textwidth}{@{\extracolsep{\fill}}lcccccccccccccc@{}}
\toprule
& \multicolumn{6}{c}{CM/1 Cover} & \multicolumn{8}{c}{CM/1 Application} \\
\cmidrule(lr){2-7}\cmidrule(lr){8-15}
& \multicolumn{3}{c}{Accuracy per field} & \multicolumn{3}{c}{All fields}
& \multicolumn{5}{c}{Accuracy per field} & \multicolumn{3}{c}{All fields} \\
\cmidrule(lr){2-4}\cmidrule(lr){5-7}\cmidrule(lr){8-12}\cmidrule(lr){13-15}
Agree & \field{surn.} & \field{given} & \field{b-date} & Share & Acc. & CER
      & \field{name} & \field{b-date} & \field{b-place} & \field{nat.} & \field{relig.} & Share & Acc. & CER \\
\midrule
5 of 5 & 98.94 & 98.45 & 96.51 & 26.59 & 98.06 & .005 & 83.12 & 84.55 & 64.65 & 77.54 & 91.08 &  4.39 & 83.24 & .103 \\
4 of 5 & 94.98 & 95.71 & 90.07 & 22.80 & 93.55 & .018 & 70.44 & 76.64 & 69.27 & 49.18 & 80.27 & 10.64 & 71.94 & .187 \\
3 of 5 & 83.39 & 84.56 & 75.59 & 20.64 & 80.87 & .065 & 57.75 & 69.21 & 57.69 & 42.89 & 55.03 & 18.99 & 56.10 & .295 \\
2 of 5 & 65.68 & 61.51 & 48.77 & 19.27 & 58.12 & .143 & 37.83 & 40.53 & 37.83 & 40.06 & 26.19 & 34.41 & 36.14 & .439 \\
1 of 5 & 39.36 & 25.95 & 22.61 & 10.58 & 28.57 & .287 &  8.62 & 11.92 & 10.52 & 22.01 &  8.16 & 31.57 & 12.54 & .541 \\
\midrule
best indiv. & 75.05 & 68.01 & 67.41 & 100 & 69.76 & .116 & 34.81 & 44.99 & 29.20 & 43.09 & 55.30 & 100 & 38.56 & .421 \\
fine-tuned & 80.50 & 69.62 & 79.74 & 100 & 76.62 & .060 & 40.49 & 47.96 & 27.49 & 69.98 & 75.78 & 100 & 52.34 & .249 \\
maj. vote & 84.20 & 77.10 & 73.64 & 100 & 78.31 & .078 & 34.41 & 43.68 & 30.89 & 35.97 & 46.84 & 100 & 38.36 & .402 \\
\emph{oracle}          & \emph{92.96} & \emph{87.06} & \emph{84.71} & 100 & \emph{88.25} & --- & \emph{51.17} & \emph{57.42} & \emph{41.87} & \emph{63.36} & \emph{75.45} & 100 & \emph{57.85} & --- \\
\botrule
\end{tabular*}
\end{table*}
Not every field profits alike. On \field{nationality} and \field{religion}, \num{500}
documents add \num{41.01} and \num{20.48} points; on \field{name}, \field{birth-date} and
\field{birth-place} the same \num{500} change accuracy far less. Nationality and
religion take their values from a small closed set, annotated following the archive's protocol,
which a model learns from a few hundred examples. Names, places and dates come from an open vocabulary, so each new document might introduce unseen values.

The zero-shot rows are thus the baseline for the ensemble without annotations in the rest of
this section, and the fine-tuned rows the reference for its selector with annotations
(Section~\ref{sec:selector-budget}).

\subsubsection{Agreement and accuracy}
\label{sec:agreement}
The ensemble rests on the assumption that a value extracted by several heterogeneous models is
more likely to be correct than one extracted by a single model. A vote can then be more
accurate than each of its members, because an error of one member is overruled when the other
members agree on a different value. This expectation is optimistic: the same mechanism overrules
a correct value whenever the other members agree on a wrong one, so the vote can be less accurate than
its best member. If the assumption holds, accuracy rises with the number of members that agree,
and the agreement count can serve as a reliability estimate without annotations. To test this,
we count for every annotated field value how many of the five members extracted the same
normalized value and report in Table~\ref{tab:agreement} the accuracy of the majority value at
each agreement level, per field and over all fields, together with the share of each level and
its character error rate. The table also gives the oracle
(Section~\ref{sec:metrics}) and, for comparison, the \emph{best individual zero-shot} model per field
(Table~\ref{tab:single}).

Table~\ref{tab:agreement} shows accuracy rising with the agreement count on every field of both document
types. The CER follows the same order.

The rise is monotonic except at the top of Applications \field{birth-place}, where unanimity is
less accurate than four of five (\SI{64.65}{\percent} against \SI{69.27}{\percent}). Place of
birth was also the hardest field after fine-tuning on CM/1~v2~\cite{Matei2026-RAI}, probably
because only the town is annotated (Section~\ref{sec:gt-convention}).

The agreement level orders the extractions, but the same level does not mean the same accuracy
everywhere. Accepting every unanimous extraction means accepting \SI{1.94}{\percent} wrong values on
Covers but \SI{16.76}{\percent} on Applications, and the share also differs between
the fields of one document type.

\begin{figure}[t]
\centering
\includegraphics[width=\columnwidth]{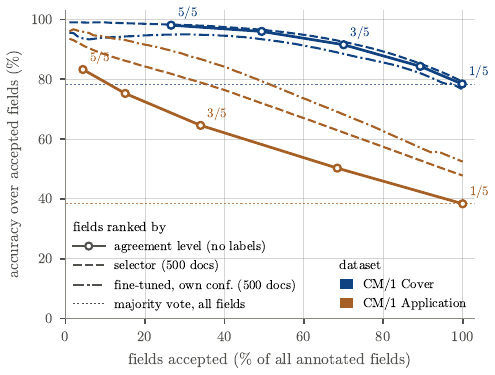}
\caption{Cumulative accuracy against the share of accepted annotated field values
(Section~\ref{sec:metrics}), CM/1 Cover and CM/1 Application test splits. Extractions are
accepted in the order named in the legend; markers on the agreement curves are the agreement
levels. The selector is fitted on \num{500} annotated documents (mean over five draws), and the
fine-tuned Qwen3.5-4B ranks its extractions by its own confidence
(Equation~\ref{eq:confidence}).}\label{fig:cumulative}
\end{figure}

As a reliability estimate, the levels are used cumulatively: the unanimous extractions are accepted first, then
each lower level in turn (Figure~\ref{fig:cumulative}, solid lines). On Covers, accepting
every extraction on which at least three of the five members agree yields \SI{91.53}{\percent}
accuracy over \SI{70.02}{\percent} of the annotated field values. Applications trace the
same curve at a lower level, and accuracy has fallen to \SI{64.56}{\percent} once a third of
their annotated field values is accepted.

As the ensemble's decision rule, the vote is \num{8.55} points more accurate than the best
zero-shot model on Covers and \num{0.20} points less accurate on
Applications, and it stays \num{9.94} and \num{19.49} points below the oracle. It leads on every Covers field, but on Applications it falls below the model most accurate
on each field except \field{birth-place}, slightly on \field{name} and \field{birth-date} and
clearly on \field{nationality} and \field{religion}, whose correct values the other four outvote
more often than they correct its errors. These are, notably, the two
fields that fine-tuning learns fastest (Section~\ref{sec:single}) and that were the easiest for
the models fine-tuned on CM/1~v2~\cite{Matei2026-RAI}, because their values come from a small
closed vocabulary of the archive's categorical terms. The same property probably makes them hard for
the vote: the value has to match the archive's term rather than the text on the form, and the
zero-shot members differ in which term they choose even when the prompt supplies the vocabulary
(Section~\ref{sec:preprocessing}).

The table also gives Qwen3.5-4B fine-tuned on \num{500} annotated documents
(Section~\ref{sec:single}), to compare the vote, which needs no annotations, with a
modest annotation effort. On Covers the vote is \num{1.69} points more accurate than the
fine-tuned model and behind only on \Fgd{}. On Applications it is \num{13.98} points
less accurate and ahead only on \field{birth-place}. The gap is largest on
\field{nationality} and \field{religion}, by \num{34.01} and \num{28.94} points, the two fields
on which the vote falls furthest below the best zero-shot model.
Sections~\ref{sec:selector-budget} and~\ref{sec:finetune} repeat this comparison for
the selector.

\begin{table}[t]
\caption{How often the majority vote corrects a model's error (\emph{Corr.}) and how often it
overrules the model's correct value (\emph{Overr.}), in percent of all annotated field values of the
CM/1 Cover and CM/1 Application test splits. \emph{Net} is the vote's gain over the model's
accuracy in Table~\ref{tab:single}, in percentage points.}\label{tab:overrule}
\setlength{\tabcolsep}{2pt}%
\begin{tabular*}{\columnwidth}{@{\extracolsep{\fill}}lrrrrrr@{}}
\toprule
& \multicolumn{3}{c}{CM/1 Cover} & \multicolumn{3}{c}{CM/1 Appl.} \\
\cmidrule(lr){2-4}\cmidrule(lr){5-7}
Model & Corr. & Overr. & Net & Corr. & Overr. & Net \\
\midrule
Qwen3.5-4B   & 11.64 & 3.09 & $+$8.55  &  7.50 & 7.70 & $-$0.20 \\
GLM+Qwen     & 15.96 & 3.76 & $+$12.20 & 18.77 & 2.27 & $+$16.50 \\
Ministral-3  & 17.13 & 2.36 & $+$14.77 &  9.25 & 9.04 & $+$0.21 \\
InternVL3.5  & 26.75 & 1.30 & $+$25.45 & 21.39 & 1.24 & $+$20.15 \\
Gemma-3-4b   & 28.92 & 1.34 & $+$27.57 & 25.12 & 2.29 & $+$22.83 \\
\botrule
\end{tabular*}
\end{table}

This brings us back to the expectation stated at the beginning of this subsection, that the
vote overrules a member's errors more often than its correct values. Table~\ref{tab:overrule}
counts both cases for each member. The vote's gain falls with the member's own accuracy in
Table~\ref{tab:single}: on both document types the order of the gains is exactly the reverse of
the order of the single-model accuracies, and the weakest members gain most. On Covers the
expectation holds for every member, the strongest included. On Applications it holds only
for the three weaker members; the correct values of the two strongest, Qwen3.5 and Ministral-3,
are overruled about as often as their errors are corrected, so the vote gains nothing over
them.

In summary, agreement orders the extractions by reliability on both document types, but how
large a share of the extractions it can accept at a given accuracy depends strongly on the document type. As
the ensemble's decision rule, the vote improves on the best zero-shot model on Covers but
not on Applications, where it overrules the correct values of the two strongest members as
often as it corrects their errors. Without annotations it is more accurate than Qwen3.5
fine-tuned on \num{500} documents on Covers but not on Applications.

\subsubsection{Ablation: tie-breaker}
\label{sec:tiebreak-ablation}

A plain majority vote cannot always decide on a value. On \SI{14.34}{\percent} of the annotated field
values of Covers and \SI{38.16}{\percent} of those of Applications, two or more values
share the highest number of extractions, mostly because no two members agree. Every vote in this
paper breaks such ties by the confidence-weighted medoid of Section~\ref{sec:tiebreak}.
Table~\ref{tab:tiebreak} compares it with seven other rules, which differ only on the tied
values: the unweighted medoid; the tied value with the greatest \emph{confidence sum} or with
the single most confident extraction; three rules that ignore what the extractions say, namely
the value of the earliest member in a fixed \emph{listing order} (we report best, mean and worst of the
\num{120} possible orders of the five members), the first value in alphabetical order and the longest value; and, as a
supervised reference, the value of the member most accurate on the field in
Table~\ref{tab:single}. The \emph{oracle tie-break} is correct whenever a tied value is the
annotated one.

\begin{table}[t]
\caption{Majority vote under eight tie-break rules (Section~\ref{sec:tiebreak-ablation}),
accuracy in percent on the tied annotated field values (\emph{Tied}) and on all annotated field
values (\emph{All}) of the CM/1 Cover and CM/1 Application test splits. Listing order is
evaluated for all \num{120} orders of the models; best and worst are taken per column. Best
rule per column in bold.}\label{tab:tiebreak}
\setlength{\tabcolsep}{2pt}%
\begin{tabular*}{\columnwidth}{@{\extracolsep{\fill}}lcccc@{}}
\toprule
& \multicolumn{2}{c}{CM/1 Cover} & \multicolumn{2}{c}{CM/1 Appl.} \\
\cmidrule(lr){2-3}\cmidrule(lr){4-5}
Rule & Tied & All & Tied & All \\
\midrule
\emph{oracle tie-break}           & \emph{62.30} & \emph{82.15} & \emph{38.54} & \emph{47.17}  \\
\midrule
medoid, conf.-weighted            & \textbf{35.51} & \textbf{78.31} & 15.43 & 38.36  \\
medoid, unweighted                & 33.25 & 77.99 & 13.78 & 37.73  \\
confidence sum                    & 29.85 & 77.50 & 15.09 & 38.23  \\
highest confidence                & 28.99 & 77.38 & 14.39 & 37.96  \\
\midrule
listing order, best               & 29.18 & 77.40 & 18.96 & 39.70  \\
listing order, mean               & 19.44 & 76.01 & 11.05 & 36.69  \\
listing order, worst              & 10.89 & 74.78 &  4.50 & 34.19  \\
lexical first                     & 22.49 & 76.45 &  7.37 & 35.28  \\
longest value                     & 18.23 & 75.83 & 13.00 & 37.43  \\
\midrule
best model per field (superv.)    & 29.10 & 77.39 & \textbf{21.39} & \textbf{40.63}  \\
\botrule
\end{tabular*}
\end{table}

The choice matters, as the rules span \num{3.53} points on Covers and \num{6.44} on
Applications. Of the rules that need neither annotations nor a choice of member order, the
confidence-weighted medoid is the most accurate on both document types, and dropping its
weights or its proximity to the other extractions lowers its accuracy. A listing order is more
accurate only on Applications, and only when it starts with Qwen3.5 or Ministral-3, the two
strongest members there, which amounts to knowing the strongest members. The supervised rule
uses this knowledge and is the most accurate on Applications, \num{2.27} points above
the medoid, but not on Covers. We therefore use the medoid, which probably works because
tied extractions are often near-misses. A perfect tie-break would still stay below
the oracle of Table~\ref{tab:agreement}, because correct extractions are also outvoted.

\subsubsection{Confidence weighting and larger candidate pools}
\label{sec:weighted}
\label{sec:pool}
We can modify vote in two places without introducing annotations: in the rule that turns the
ensemble members' extractions into one final value and in the pool of candidates it chooses from. If the members'
confidences carry information beyond the count, weighting by them should improve on simple
counting. If the members' alternatives often contain the annotated value, a larger pool should raise
the oracle and, ideally, the vote.

For the rule, we compare the majority vote with three confidence-weighted scores. All of them use
the same confidence per extraction (Equation~\ref{eq:confidence}) and differ only in how they
accumulate it over the members that extracted the same value. With the candidates $V$, the
producing members $M(v)$ and the confidences $c_m(v)$ of Section~\ref{sec:normalisation}, a
value a member repeats across beam sequences counts once and does not outvote other members.
Every rule outputs $\hat{v} = \argmax_{v \in V} s(v)$ under one of four scores,
\begin{equation}
\begin{aligned}
s_{\text{maj}}(v)  &= |M(v)|                                      && \text{majority vote,} \\
s_{\text{sum}}(v)  &= \textstyle\sum_{m \in M(v)} c_m(v)          && \text{confidence sum,} \\
s_{\text{mean}}(v) &= s_{\text{sum}}(v) \,/\, |M(v)|              && \text{mean confidence,} \\
s_{\text{max}}(v)  &= \textstyle\max_{m \in M(v)} c_m(v)          && \text{highest confidence.}
\end{aligned}
\label{eq:votingrules}
\end{equation}
Ties under the three confidence rules are rare, since two values must accumulate exactly the
same confidence. On any pool they decide at most \SI{1.13}{\percent} of annotated field values,
far fewer than the ties of the majority vote (Section~\ref{sec:tiebreak-ablation}). They do
occur, however, and for consistency every rule settles them by the medoid of
Equation~\ref{eq:tiebreak}, so the four rules differ only in their score.

\begin{table*}[t]
\caption{Voting rules (rows, Equation~\ref{eq:votingrules}) against candidate pools (columns,
Section~\ref{sec:pool}), accuracy in percent on the CM/1 Cover and CM/1 Application test splits.
\emph{oracle} is the share of annotated field values whose value is among the pool's
candidates. Best rule per document type in bold.}\label{tab:weighted}
\setlength{\tabcolsep}{3pt}%
\begin{tabular*}{\textwidth}{@{\extracolsep{\fill}}lcccc c cccc@{}}
\toprule
& \multicolumn{4}{c}{CM/1 Cover} & & \multicolumn{4}{c}{CM/1 Application} \\
\cmidrule(lr){2-5}\cmidrule(lr){7-10}
Rule & \field{greedy} & \field{topn} & \field{beam} & \field{all} & &
       \field{greedy} & \field{topn} & \field{beam} & \field{all} \\
\midrule
majority vote, $s_{\text{maj}}$           & 78.31 & 78.55 & 79.12 & \textbf{79.19} & & 38.36 & 38.28 & 40.80 & 40.43 \\
confidence sum, $s_{\text{sum}}$          & 77.49 & 78.18 & 78.53 & 78.90 & & 38.22 & 39.33 & 41.86 & \textbf{42.26} \\
highest confidence, $s_{\text{max}}$      & 70.55 & 70.55 & 69.71 & 69.67 & & 31.37 & 31.40 & 31.05 & 30.70 \\
mean confidence, $s_{\text{mean}}$        & 59.23 & 56.74 & 52.22 & 49.98 & & 27.26 & 25.86 & 22.76 & 21.23 \\
\midrule
\emph{oracle}      & \emph{88.25} & \emph{91.28} & \emph{91.26} & \emph{93.00} & &
                       \emph{57.85} & \emph{62.10} & \emph{65.76} & \emph{68.32} \\
\botrule
\end{tabular*}
\end{table*}

For the pool, we compare the \field{greedy} and \field{beam} pools of Section~\ref{sec:storage}
with two further ones. The stored five most probable alternatives per token are, where the
handwriting is ambiguous, competing readings of the same characters. \field{topn} adds, for
every greedy extraction, variants obtained by substituting these alternatives. Substituting freely would give
$5^{L}$ variants of $L$ tokens. \field{topn} therefore substitutes only at uncertain tokens,
where the log-probabilities of the member's two best alternatives differ by less than \num{2}.
It scores each variant by the sum of its tokens' log-probabilities and keeps the $n=5$
highest-scoring variants, which always include the greedy extraction.
Note, a \field{beam} candidate is an actual
decoder output, whereas a \field{topn} candidate comes from
substitutions, not decoding. \field{all} is the union of the three pools.

Table~\ref{tab:weighted} gives the four rules on all four pools. On the greedy pool no weighting
improves on the majority vote. The closest, the confidence sum, is \num{0.82} points less accurate on
Covers and \num{0.14} on Applications. The majority vote owes part of this lead to the medoid
tie-break, as with the best listing order it would be slightly less accurate than the
confidence sum on Covers (Table~\ref{tab:tiebreak}).

The confidences themselves probably explain why weighting does not help. On Covers they are
nearly saturated, so summing them almost reproduces the number of members, and they differ
little between correct and wrong extractions (medians \num{0.987} and \num{0.900}), too little
to overturn a three-against-two split. On Applications they are lower and spread further,
and there the confidence sum comes closest to the majority vote.
The two rules that ignore the count, highest and mean confidence, are
at least \num{6.99} points less accurate on both document types, because they let one confident
member outvote four others. A larger pool raises neither by more than \num{0.03} points,
probably because it offers more values to be confidently wrong about.

The larger pools raise the oracle by up to \num{4.75} points on Covers and
\num{10.47} on Applications, far more than they raise the accuracy of any rule. The majority vote gains at most \num{0.24} points from \field{topn}
but \num{0.81} and \num{2.44} points from \field{beam}.
Part of this gain does not come from the larger pool, since four of the five members extract
more field values correctly with their highest-scoring beam sequence than greedily; the rest
comes from the lower-ranked sequences. Of the confidence-weighted rules, only the confidence
sum is ever more accurate than the majority vote, and only on the three larger
pools of Applications, by at most \num{1.83} points. Applications have the least saturated confidences and the largest accuracy differences
between members (Table~\ref{tab:single}), so confidence may tell more there, but
gains this small on one document type are only a hint.

In summary, confidence weighting improves on the majority vote only on the larger pools of
Applications, and a larger pool helps the majority vote mainly through beam-search
sequences, at the cost of additional decoding passes. Section~\ref{sec:pool-selector} returns to the same pools with a learned
rule.

\subsection{Trainable selector}
\label{sec:selection}
\begin{table*}[t]
\caption{Comparison of the selector with the label-free rules on the four candidate pools, CM/1
Cover test split, accuracy in percent per field. \emph{selector, full} is fitted on the full train split, \emph{selector, 500} on
\num{500} annotated documents (mean over the five draws of Table~\ref{tab:budget}, standard
deviation at most \num{0.29} points). \emph{best individual zero-shot} (GLM+Qwen on \Fnn{},
Qwen3.5 otherwise) and \emph{fine-tuned, $n=500$} are repeated from Table~\ref{tab:single},
\emph{majority vote} and \emph{confidence sum} from Table~\ref{tab:weighted}. Below each pool
name is the number of candidates per model. Best pool per
column and selector row in bold.}\label{tab:pool}
\setlength{\tabcolsep}{3pt}%
\begin{tabular*}{\textwidth}{@{\extracolsep{\fill}}llcccc@{}}
\toprule
Pool & Rule & \Fnn{} & \Fvn{} & \Fgd{} & All \\
\midrule
\field{greedy}
  & best individual zero-shot & 75.05 & 68.01 & 67.41 & 69.76 \\
  & fine-tuned, $n=500$ & 80.50 & 69.62 & 79.74 & 76.62 \\
(1/model) & majority vote     & 84.20 & 77.10 & 73.64 & 78.31 \\
  & confidence sum    & 83.36 & 75.87 & 73.24 & 77.49 \\
  & selector, full    & 86.80 & 78.93 & 76.12 & 80.62 \\
  & selector, 500     & 85.52 & 77.50 & 74.20 & 79.08 \\
  & \emph{oracle}     & \emph{92.96} & \emph{87.06} & \emph{84.71} & \emph{88.25} \\
\midrule
\field{topn}
  & majority vote     & 85.09 & 76.79 & 73.77 & 78.55 \\
(up to 5/model) & confidence sum    & 84.33 & 76.35 & 73.86 & 78.18 \\
  & selector, full    & 86.66 & 78.45 & 75.82 & 80.31 \\
  & selector, 500     & 85.99 & 77.32 & 74.28 & 79.20 \\
  & \emph{oracle}     & \emph{94.87} & \emph{89.49} & \emph{89.47} & \emph{91.28} \\
\midrule
\field{beam}
  & majority vote     & 84.83 & 77.83 & 74.69 & 79.12 \\
(up to 5/model) & confidence sum    & 84.37 & 76.89 & 74.32 & 78.53 \\
  & selector, full    & \textbf{88.03} & \textbf{80.81} & \textbf{76.73} & \textbf{81.86} \\
  & selector, 500     & 86.88 & \textbf{79.11} & \textbf{75.13} & \textbf{80.37} \\
  & \emph{oracle}     & \emph{95.13} & \emph{90.81} & \emph{87.83} & \emph{91.26} \\
\midrule
\field{all}
  & majority vote     & 85.12 & 78.11 & 74.34 & 79.19 \\
(all of the above) & confidence sum    & 84.78 & 77.51 & 74.40 & 78.90 \\
  & selector, full    & 87.56 & 80.24 & 76.14 & 81.31 \\
  & selector, 500     & \textbf{86.90} & 78.94 & 74.90 & 80.25 \\
  & \emph{oracle}     & \emph{96.14} & \emph{92.23} & \emph{90.64} & \emph{93.00} \\
\botrule
\end{tabular*}
\end{table*}
\begin{table*}[t]
\caption{The comparison of Table~\ref{tab:pool} on the CM/1 Application test split, accuracy in
percent per field; for \emph{selector, 500} the standard deviation over the draws is
at most \num{0.59} points. \emph{best individual zero-shot} is Ministral-3 on \field{b-place} and
\field{nat.} and Qwen3.5 otherwise and overall. Best pool per column and selector row in bold.}\label{tab:pool-app}
\begin{tabular*}{\textwidth}{@{\extracolsep{\fill}}llcccccc@{}}
\toprule
Pool & Rule & \field{b-date} & \field{b-place} & \field{name} & \field{nat.} & \field{relig.}
     & All \\
\midrule
\field{greedy}
  & best individual zero-shot & 44.99 & 29.20 & 34.81 & 43.09
                      & 55.30 & 38.56 \\
  & fine-tuned, $n=500$ & 47.96 & 27.49 & 40.49 & 69.98
                      & 75.78 & 52.34 \\
(1/model) & majority vote     & 43.68 & 30.89 & 34.41 & 35.97
                      & 46.84 & 38.36 \\
  & confidence sum    & 42.89 & 29.29 & 33.64 & 33.97
                      & 51.31 & 38.22 \\
  & selector, full    & 50.72 & 35.60 & 43.12 & 55.10
                      & 66.45 & 50.20 \\
  & selector, 500     & 49.00 & 34.11 & 40.68 & 51.79
                      & 63.34 & 47.78 \\
  & \emph{oracle}     & \emph{57.42} & \emph{41.87} & \emph{51.17} & \emph{63.36}
                      & \emph{75.45} & \emph{57.85} \\
\midrule
\field{topn}
  & majority vote     & 44.08 & 31.72 & 32.68 & 36.41
                      & 46.51 & 38.28 \\
(up to 5/model) & confidence sum    & 44.53 & 31.22 & 33.34 & 36.21
                      & 51.35 & 39.33 \\
  & selector, full    & 50.82 & 35.92 & 42.70 & 58.62
                      & 65.37 & 50.69 \\
  & selector, 500     & 49.21 & 34.87 & 40.98 & 56.03
                      & 63.01 & 48.82 \\
  & \emph{oracle}     & \emph{64.02} & \emph{46.61} & \emph{54.32} & \emph{69.91}
                      & \emph{75.65} & \emph{62.10} \\
\midrule
\field{beam}
  & majority vote     & 41.99 & 29.72 & 35.11 & 48.64
                      & 48.56 & 40.80 \\
(up to 5/model) & confidence sum    & 42.68 & 30.27 & 35.35 & 47.23
                      & 53.75 & 41.86 \\
  & selector, full    & 51.84 & \textbf{38.30} & \textbf{47.05} & \textbf{63.10}
                      & \textbf{69.35} & \textbf{53.93} \\
  & selector, 500     & 50.39 & 36.66 & 44.35 & 58.96
                      & \textbf{65.07} & 51.08 \\
  & \emph{oracle}     & \emph{60.06} & \emph{48.23} & \emph{57.39} & \emph{78.61}
                      & \emph{84.52} & \emph{65.76} \\
\midrule
\field{all}
  & majority vote     & 43.93 & 30.98 & 35.22 & 43.86
                      & 48.14 & 40.43 \\
(all of the above) & confidence sum    & 45.10 & 31.88 & 35.91 & 44.51
                      & 53.89 & 42.26 \\
  & selector, full    & \textbf{52.20} & 38.17 & 46.55 & 62.35
                      & 68.42 & 53.54 \\
  & selector, 500     & \textbf{50.51} & \textbf{36.86} & \textbf{44.48} & \textbf{59.20}
                      & 64.85 & \textbf{51.18} \\
  & \emph{oracle}     & \emph{65.89} & \emph{51.35} & \emph{59.73} & \emph{79.69}
                      & \emph{84.93} & \emph{68.32} \\
\botrule
\end{tabular*}
\end{table*}

The majority vote leaves a large gap to the oracle (Section~\ref{sec:agreement}). On many
annotated field values one member extracted the annotated value, but the vote chose another, and
neither the number of agreeing members nor their confidences tell which of the competing
candidates is correct (Section~\ref{sec:weighted}). Annotated documents provide examples from
which this can be learned, for instance which member to trust on which field. We ask on
which fields and pools the selector of Section~\ref{sec:selector-method} gains over the vote
(Section~\ref{sec:pool-selector}) and how many annotated documents it needs
(Section~\ref{sec:selector-budget}).

\subsubsection{Fields and candidate pools}
\label{sec:selector-app}
\label{sec:pool-selector}
We fit the selector on each candidate pool (Section~\ref{sec:pool}), once on the full train
split (\num{120}K cover and \num{90}K application documents) and once on the budget of \num{500} annotated
documents. Tables~\ref{tab:pool} and~\ref{tab:pool-app} compare it on the test split with the
label-free rules, the best zero-shot model, Qwen3.5 fine-tuned on \num{500} documents and the oracle.

Three trends hold throughout both tables. The selector is overall more accurate than the majority vote,
the confidence sum and the best zero-shot model. Its gain is much larger on Applications than on Covers. Depending on the
pool it amounts to between \SI{47.01}{\percent} and \SI{60.75}{\percent} of the largest
possible gain from the vote to the oracle on Applications but only to between
\SI{13.83}{\percent} and \SI{23.24}{\percent} on Covers. And it is most accurate on the \field{beam} pool, not on the
largest one.

Two fields stand out. On Applications \field{nationality} and \field{religion}, the vote falls
below the zero-shot baseline (Section~\ref{sec:agreement}), whereas the trained selector
on the \field{greedy} pool is \num{12.01} and \num{11.15} points above that model. These are
the two fields whose annotation is an archival term rather than a transcription
(Section~\ref{sec:gt-convention}). The members probably disagree less about
what the form says than about which term the archive would use, and the selector can learn whose
choice to trust.
The features the selector uses most often fit this explanation. Which member produced a
candidate matters more to it on Applications than on Covers. Beyond that it relies mostly
on how a candidate compares with its rivals, such as how much its characters differ from theirs,
and on how narrowly its member preferred it over another token. The plain confidences matter less.
A confidence-weighted vote cannot use such comparisons, as it sees each candidate's
confidence alone.

Fitted on \num{500} annotated documents, the selector is more accurate than Qwen3.5-4B
fine-tuned on the same number of documents on every field and pool except Covers \Fgd{} and
Applications \field{nationality} and \field{religion}. On the latter two, fine-tuning is more
accurate by more than ten points on every pool. A fine-tuned model learns the archive's terms from the
annotations (Section~\ref{sec:single}), whereas the selector can only choose among the terms the
zero-shot members offer.

The larger pools raise the oracle far more than the selector's accuracy, same as they did for the
vote (Section~\ref{sec:weighted}), and the selector gains more from \field{beam} than from \field{topn}. On Covers,
both raise the oracle by about three points, yet with \field{beam} the selector gains
\num{1.24} points and with \field{topn} it loses \num{0.31}, and Applications show the same
order. The \field{all} pool has the highest oracle on both document types, but its selector is
less accurate than on \field{beam}. The difference probably lies in how the candidates arise
(Section~\ref{sec:pool}). A \field{topn} candidate combines substitutions the decoder never
produced together, so its probability says little about whether it is correct.

\subsubsection{Annotation budget}
\label{sec:selector-budget}
\label{sec:selector}
\begin{table}[tb]
\caption{Selector accuracy in percent against the number of annotated documents it is fitted
on, CM/1 Cover and CM/1 Application test splits, mean over five draws of the documents (standard
deviation at most \num{0.43} points). Documents are drawn at random except in the
rows \emph{lowest agr.} and \emph{stratified}, which takes \num{100} documents per agreement
level, a document's level being its mean field agreement rounded (on CM/1 Application, level 5
takes documents with at least three unanimous fields).
The majority vote and the oracle (italics) need no annotated
documents. \emph{fine-tuned, $n=500$} is Qwen3.5-4B fine-tuned on \num{500} documents
(Table~\ref{tab:single}). Best per pool in bold.}\label{tab:budget}
\begin{tabular*}{\columnwidth}{@{\extracolsep{\fill}}llccc@{}}
\toprule
 & & Cover & & Application \\
\cmidrule(lr){3-3}\cmidrule(lr){5-5}
Pool & Annotated docs & Accuracy & & Accuracy \\
\midrule
\multirow{5}{*}{\field{greedy}}
 & majority vote & \emph{78.31} & & \emph{38.36} \\
 & \num{500}              & 79.08 & & 47.78 \\
 & \num{1000}             & 79.40 & & 48.51 \\
 & all (\num{120}K/\num{90}K) & \textbf{80.62} & & \textbf{50.20} \\
 & \emph{oracle}        & \emph{88.25} & & \emph{57.85} \\
\midrule
\multirow{7}{*}{\field{beam}}
 & majority vote & \emph{79.12} & & \emph{40.80} \\
 & \num{500}              & 80.37 & & 51.08 \\
 & \quad lowest agr.     & 79.20 & & 49.22 \\
 & \quad stratified      & 80.22 & & 50.61 \\
 & \num{1000}             & 80.70 & & 51.93 \\
 & all (\num{120}K/\num{90}K) & \textbf{81.86} & & \textbf{53.93} \\
 & \emph{oracle}        & \emph{91.26} & & \emph{65.76} \\
\midrule
\multicolumn{2}{@{}l}{fine-tuned, $n=500$} & 76.62 & & 52.34 \\
\botrule
\end{tabular*}
\end{table}
The full train split shows what the selector can achieve, but an archive will rarely annotate a
hundred thousand documents. To find out how many it needs, we additionally fit the selector on
\num{500} and \num{1000} annotated documents and evaluate every fit on the test split. We use
the \field{greedy} pool and the \field{beam} pool, on which the selector fitted on the full
train split is most accurate (Section~\ref{sec:pool-selector}). The subsets are
drawn at document level, the unit an archive annotates; \num{500}
documents contain between \num{2196} and \num{2328} annotated field values on Covers and
\num{2500} on Applications. Each budget is drawn at random five times; Table~\ref{tab:budget}
reports the mean.

The selector is more accurate than the vote at every budget, but by very different amounts on
the two document types (Table~\ref{tab:budget}). On Applications, \num{500} annotated
documents already add \num{9.42} of the \num{11.84} points that the full train split adds over
the vote. On Covers it has less to add and needs more data, as \num{500}
documents add \num{0.77} of \num{2.31} points. The \field{beam} pool shows the same contrast.

At the same budget the selector can be compared with fine-tuning a single model. When both use
\num{500} annotated documents, the selector on the \field{beam} pool is \num{3.75} points more
accurate than the fine-tuned Qwen3.5-4B on Covers but \num{1.26} points less accurate on
Applications (Table~\ref{tab:budget}), because fine-tuning is far more accurate on
\field{nationality} and \field{religion} (Section~\ref{sec:pool-selector}). The \field{greedy} pool
shows the same pattern. Section~\ref{sec:finetune} returns to it.

Which documents are annotated matters as well. A selector fitted on the \num{500} documents with
the lowest mean agreement, the least reliable by the agreement count, is less accurate
than one fitted on a random draw, by \num{1.17} points on Covers and \num{1.86} on
Applications, whereas \num{100} documents from each agreement level come within half a point
of it (Table~\ref{tab:budget}). A fit on hard cases alone probably never sees a correct,
unanimous extraction. Unlike You et al.~\cite{You2022-Predicting}, who find
low-agreement samples more useful than random ones for retraining, the selector needs all
agreement levels.

As a reliability estimate, the score of the selector fitted on \num{500}
documents follows a curve similar to that of the agreement count, close to it on Covers and
above it on Applications (Figure~\ref{fig:cumulative}, dashed). Qwen3.5-4B fine-tuned on the
same documents and ordered by its own confidence (dash-dot) lies above both on Applications,
partly because it is more accurate overall, but not on Covers.

In summary, on Applications \num{500} annotated documents give most of the selector's gain,
while on Covers there is less to gain and more documents are needed for it. At this budget
the selector is more accurate than fine-tuning on Covers but not on Applications.
The annotated documents are best drawn at random.

\subsection{Fine-tuned ensemble members}
\label{sec:finetune}
\label{sec:supervised}
\label{sec:ft-members}

The annotated documents can also be used to fine-tune the five ensemble members. We ask whether
the fine-tuned ensemble is more accurate than one model fine-tuned on the same documents, how
much the selector gains from fine-tuned members, and whether the members should share the
documents or each get a distinct subset, which may make their errors more varied.

Every member is fine-tuned the same way as in Section~\ref{sec:single}; GLM-OCR outputs the JSON
directly now instead of serving as the transcription stage of the composite model. In the \emph{shared}
design all five members are fine-tuned on the same \num{500} documents, in the \emph{distinct}
design each member on its own \num{100} of them (5$\times$100). The selector has to be fitted
on documents its members did not train on, because a member's extractions of its own training
documents are almost all correct and show nothing of its errors. In the distinct design every
document is unseen by four of the five members, so we fit the selector out-of-fold, as in
stacked generalization~\cite{Wolpert1992-Stacked}. On each document, the extractions of the
member trained on it are left out. The shared design leaves no unseen document, and we fit its
selector on the members' own training documents only to show this effect (in-sample).

With the same \num{500} documents, fine-tuning all five members and combining them by the
majority vote is more accurate than fine-tuning one model (Table~\ref{tab:ftensemble}). The vote
exceeds the best fine-tuned member, Ministral-3 on Covers and Qwen3.5 on Applications,
by \num{7.43} and \num{1.62} points, and thus also the single fine-tuned Qwen3.5-4B, as well as
the selector over the zero-shot members fitted on the same documents.
The members also agree more often. Unanimous extractions make up \SI{45.83}{\percent} and \SI{18.97}{\percent} of the
annotated field values, against \SI{26.59}{\percent} and \SI{4.39}{\percent} zero-shot, and their
accuracy rises from \SI{98.06}{\percent} to \SI{99.02}{\percent} on Covers and
\SI{83.24}{\percent} to \SI{90.64}{\percent} on Applications. Agreement still marks reliable
extractions.

Dividing the documents among the members is less accurate on both document types. The distinct
members do err more differently, since their vote gains \num{10.42} points over their best
member on Covers, against \num{7.43} for the shared members. But each member sees only a
fifth of the documents and is less accurate for it, and even the oracle of the distinct members
is lower, by \num{3.22} points on Covers and \num{4.95} on Applications. The more varied
errors do not make up for this.

Fitted on the same \num{500} documents, the selector is at most three points more accurate
over fine-tuned than over zero-shot members. Fitted out-of-fold on the distinct members, it
stays below the majority vote over the shared members
(Table~\ref{tab:ftensemble}). Each selector is compared with the
majority vote over the members it chooses among, and against this vote the selector over the
fine-tuned members gains much less. On Applications it exceeds the vote of the distinct
members by \num{2.55} points, whereas the selector over the zero-shot members exceeds the
zero-shot vote by \num{9.47} points. On Covers it falls \num{0.21} points below the vote of
the distinct members. This is not an effect of the out-of-fold fit,
since removing one member from the test split, as in fitting, barely changes its gain over the
vote.
Fitted in-sample on the shared members, it is less accurate than their vote, as expected. The fine-tuned members probably leave less
for a selector to learn, since they agree more often and have learned the archival terms
themselves.

In summary, fine-tuning all five members on the same \num{500} documents and combining them by
the majority vote is more accurate than fine-tuning any single model on these documents. Dividing the
documents makes the members more complementary but weaker, and a selector gains little from
fine-tuned members.

\begin{table}[t]
\caption{Ensembles of members fine-tuned within a budget of \num{500} annotated documents, CM/1
Cover and CM/1 Application test splits, accuracy in percent. \emph{zero-shot}: the selector on
the \num{500} fine-tuning documents, not on the random draws of Table~\ref{tab:budget};\emph{shared 500}: all members and
the selector (in-sample) on the same \num{500} documents; \emph{5$\times$100 distinct}: each
member on its own \num{100}, the selector out-of-fold on all \num{500}
(Section~\ref{sec:ft-members}).
\emph{best member} is the member most accurate over all fields. \emph{single} is Qwen3.5-4B fine-tuned on the \num{500} documents
(Table~\ref{tab:single}).}\label{tab:ftensemble}
\setlength{\tabcolsep}{3pt}%
\begin{tabular*}{\columnwidth}{@{\extracolsep{\fill}}llcc@{}}
\toprule
Members & Rule & Cover & Appl. \\
\midrule
\multirow{7}{*}{zero-shot}
  & best member   & 69.76 & 38.56 \\
  & majority vote, \field{greedy} & 78.31 & 38.36 \\
  & majority vote, \field{beam}   & 79.12 & 40.80 \\
  & selector, \field{greedy}      & 79.01 & 47.83 \\
  & selector, \field{beam}        & 80.33 & 50.99 \\
  & \emph{oracle}, \field{greedy} & \emph{88.25} & \emph{57.85} \\
  & \emph{oracle}, \field{beam}   & \emph{91.26} & \emph{65.76} \\
\midrule
\multirow{6}{*}{shared 500}
  & best member   & 79.84 & 52.45 \\
  & majority vote, \field{greedy} & 87.27 & 54.07 \\
  & majority vote, \field{beam}   & 88.43 & 53.85 \\
  & selector, \field{greedy}      & 82.61 & 51.31 \\
  & \emph{oracle}, \field{greedy} & \emph{94.12} & \emph{65.44} \\
  & \emph{oracle}, \field{beam}   & \emph{96.62} & \emph{70.58} \\
\midrule
\multirow{7}{*}{\shortstack[l]{5$\times$100\\distinct}}
  & best member   & 71.32 & 45.94 \\
  & majority vote, \field{greedy} & 81.74 & 47.23 \\
  & majority vote, \field{beam}   & 83.44 & 46.85 \\
  & selector, \field{greedy} & 81.53 & 49.78 \\
  & selector, \field{beam}   & 83.30 & 50.49 \\
  & \emph{oracle}, \field{greedy} & \emph{90.90} & \emph{60.49} \\
  & \emph{oracle}, \field{beam}   & \emph{94.50} & \emph{65.15} \\
\midrule
\multicolumn{2}{@{}l}{single, $n=500$} & 76.62 & 52.34 \\
\botrule
\end{tabular*}
\end{table}

\section{Discussion}
\label{sec:discussion}

This section discusses the interpreted fields and what agreement and confidence express, and
closes with the limitations.

\subsection{Interpreted fields}
\label{sec:interpreted}
On Applications, \field{nationality} and \field{religion} are annotated with categorical terms from the
archive's closed vocabulary rather than the text on the form (Section~\ref{sec:gt-convention}).
On these interpreted fields the vote falls below the best zero-shot model, because the members
differ in which term they choose (Section~\ref{sec:agreement}). A selector learns whose choice to
trust and rises above that model (Section~\ref{sec:pool-selector}), but a single model
fine-tuned on the same documents stays more accurate (Section~\ref{sec:selector-budget}), and
fine-tuned members leave a selector little to gain (Section~\ref{sec:finetune}). Annotations of
interpreted fields are therefore worth more when they teach the members the archive's terms than
when they teach a selector whom to trust. On Covers, whose annotations mostly follow the form,
the selector is more accurate than a single fine-tuned model. The more of a collection's fields
are interpreted, the more an archive can probably expect from fine-tuning.

\subsection{Agreement and confidence}
\label{sec:orderings}
Neither the agreement count nor the selector's score is a calibrated probability. A unanimous
extraction is wrong several times as often on Applications as on Covers, and the share
differs between fields (Section~\ref{sec:agreement}). The same agreement level therefore
does not mean the same reliability in every collection or field.

Agreement marks reliable extractions only if an incorrect extraction is unlikely to be repeated
by other members. Three of the five members share a Qwen language model
(Section~\ref{sec:models}), and confident errors are known to recur across models that share
components or training data~\cite{Ding2026-Agreement}. A comparison of the members' errors
shows, however, that members sharing a language model or training documents err only
slightly more alike, and that two erring members mostly extract different wrong values. Shared
components therefore hardly weaken agreement as a reliability signal.

Two observations probably hold beyond CM/1, since they follow from the shortness of field
values and from how candidates arise. Saturated token confidences serve better for comparing
rival candidates than as voting weights (Sections~\ref{sec:weighted}
and~\ref{sec:pool-selector}), and a pool is worth enlarging only with candidates the decoder
actually produced.

\subsection{Limitations}
\label{sec:limitations}
Every rule in this paper selects among the extractions, so none can be more accurate than the
oracle. On Applications, no member extracts the annotated value for \SI{34.24}{\percent} of
the annotated field values even in the \field{beam} pool. Part of these values follow conventions of an archive that a zero-shot model
was not trained on, such as re-spelled names (Section~\ref{sec:gt-convention}), and we cannot
separate this part from merely misread values without transcribing a sample of the forms. A
combiner that builds a value from the candidates and their token alternatives, rather than selecting one, could exceed the oracle on the misread part.

The members are used zero-shot, but their prompts were developed on \num{60} cover and
\num{100} application documents of the validation split (Section~\ref{sec:preprocessing}).
These documents showed general properties of a prompt rather than values of this collection:
to name the printed labels of the form, to ask for values as written, to list the closed
vocabulary of an interpreted field and to give no example values. Apart from the vocabularies,
these properties probably carry over to other forms.

\section{Use in an archival workflow}
\label{sec:workflow}

The experiments suggest the following procedure. For a new collection, the archive should adapt
the prompt guidelines of Section~\ref{sec:preprocessing} to the printed labels of its forms and to its
archival terms. These can be checked on a few annotated documents (Section~\ref{sec:limitations}).
Without annotations, the archive should use the ensemble with majority vote and correct its
extractions by hand, starting with the lowest agreement, as far as capacity allows
(Section~\ref{sec:agreement}). Thresholds for accepting extractions unreviewed should be set per field on
a small annotated sample (Section~\ref{sec:orderings}).

The corrections made in review are probably poor training data, because a selector fitted on
the documents with the lowest agreement is less accurate than one fitted on a random draw
(Section~\ref{sec:selector-budget}). To fit a selector or fine-tune the members, the archive
should therefore annotate a random sample of documents in full.

With a few hundred annotated documents, the archive should fine-tune all five members
rather than fit a selector, and keep the majority vote (Section~\ref{sec:finetune}). This is the
most beneficial use of the annotations, because the members learn to map readings to the
archive's categorical terms (Section~\ref{sec:interpreted}). A selector should only be fitted
where no GPU is available for fine-tuning.

\section{Conclusion}
\label{sec:conclusion}

We studied how an archive can extract fields from digitized forms with an ensemble of five
heterogeneous zero-shot vision--language models, depending on how many annotated documents
it can provide.

Without annotations, the agreement of heterogeneous models both chooses a value and estimates
its reliability. Where annotations exist, they are worth more when they teach the members the
archive's conventions than when they teach a combiner whom to trust, above all on interpreted
fields. From these findings, we derived recommendations on how an archive can apply the ensemble
in its workflow.

Future work concerns combiners that construct a value rather than select one, ensembles that
mix fine-tuned and zero-shot members, and the transfer of the prompts to other archival
collections.

\backmatter

\bmhead{Acknowledgments}
This work was partially funded by the Lamarr Institute for Machine Learning and Artificial Intelligence.

\bibliography{refs}

\end{document}